\documentclass[11pt,a4paper]{article}
\usepackage[margin=0.75in]{geometry}
\usepackage[utf8]{inputenc}
\usepackage{cmap}
\usepackage[T1]{fontenc}
\usepackage{lmodern}
\usepackage{booktabs, multirow, pifont}
\usepackage[square, numbers]{natbib}     %[square, numbers]
\usepackage[colorlinks=true]{hyperref}
\usepackage{amssymb, amsthm, amsmath, amsfonts}
\usepackage{authblk, dsfont, mathrsfs, color, bm, enumitem, mathtools}
\usepackage{subfigure, graphicx, transparent}
\usepackage{dirtytalk}
\graphicspath{{figures/}}
\usepackage[dvipsnames]{xcolor}
\usepackage{comment}
\hypersetup{colorlinks, linkcolor={red!80!black}, citecolor={blue!80!black}, urlcolor={ForestGreen}}
\usepackage{mdframed}

\theoremstyle{definition}
\newtheorem{theorem}{Theorem}[section]
\newtheorem{definition}[theorem]{Definition}
\newtheorem{assumption}[theorem]{Assumption}
\newtheorem{proposition}[theorem]{Proposition}
\newtheorem{corollary}[theorem]{Corollary}
\newtheorem{lemma}[theorem]{Lemma}
\newtheorem{remark}[theorem]{Remark}
\newtheorem{example}[theorem]{Example}

\DeclareMathOperator*{\argmax}{arg\,max}
\DeclareMathOperator*{\argmin}{arg\,min}

\DeclareUnicodeCharacter{211D}{\ensuremath{\mathbb R}}

\DeclarePairedDelimiterX{\inner}[2]{\langle}{\rangle}{#1, #2}

\newcommand{\R}{\mathbb{R}}

\newcommand{\cF}{\mathcal{F}}
\newcommand{\E}{\mathbb{E}}
\newcommand{\Prob}{\mathbb{P}}
\newcommand{\norm}[1]{\left\| #1 \right\|}

\usepackage{dsfont}
\usepackage{xspace}
\usepackage{mathrsfs}
\usepackage{upgreek}
\newcommand{\Rd}{{\R^d}}

\newcommand{\normof}[1]{\left\Vert #1 \right\Vert}

\newcommand{\setof}[1]{\left\{ #1 \right\} }

\DeclareMathOperator{\polar}{polar}
\DeclareMathOperator{\rank}{rank}

\title{Trajectory-Adaptive Stopping Rules for Muon and its Variants}
\author[1]{Liviu Aolaritei$^*$}
\author[2]{Benjamin Dupuis$^*$}
\author[3]{Maxime Haddouche}
\author[2]{Patrick Rebeschini}

\affil[1]{Department of Electrical Engineering and Computer Sciences, UC Berkeley, USA  \protect\\
\texttt{liviu.aolaritei@berkeley.edu}}
\affil[2]{Department of Statistics, University of Oxford, UK \protect\\
\texttt{\{benjamin.dupuis, patrick.rebeschini\}@stats.ox.ac.uk}}
\affil[3]{CNRS, Université Paris Dauphine--PSL, France \protect\\
\texttt{maxime.haddouche@cnrs.fr}}

\date{}

\begin{document}
\maketitle

\begin{abstract}
We study how Muon can use the information revealed along its trajectory to monitor its progress and decide when to stop. For smooth nonconvex objectives, we measure progress by the average gradient norm, which Muon cannot observe directly. Viewing each run as a sequential experiment, we construct trajectory-adaptive confidence sequences for this average that allow Muon to stop as soon as a prescribed accuracy can be certified. We allow the update direction to be any fixed measurable function of the momentum matrix, so the results cover SGD with momentum, ideal Muon, and Muon with a fixed number of Newton--Schulz iterations. The guarantees permit predictable stepsizes and momentum weights under either conditionally sub-Gaussian noise or bounded conditional variance. Given valid bounds on smoothness, initial suboptimality, and gradient noise, the confidence sequences can be updated recursively with a fixed number of additional scalars, without additional stochastic gradients or objective evaluations. We further study their behavior for ideal Muon under schedules specified without a target horizon. The expected size of the bounds recovers the known $t^{-1/4}$ decay order up to a logarithmic factor, while their dependence on the observed trajectory permits faster certification. In particular, under the same schedules, the bounds are $\mathcal O(t^{-1/2})$ on trajectories with square-summable stochastic gradient norms. Numerical experiments illustrate the trajectory adaptivity of our confidence sequences, which track changes in the true average gradient norm along individual runs.
\end{abstract}

%--------------------------------------------------------------------------------
%--------------------------------------------------------------------------------
%--------------------------------------------------------------------------------

\section{Introduction}

\begingroup
\renewcommand\thefootnote{}
\footnotetext{$^*$: Equal contribution.}
\endgroup

Muon~\cite{jordan2024muon} has emerged as a promising optimizer for large language models, with numerical experiments reporting substantial gains in training efficiency over AdamW~\cite{liu2025muon,shah2025practical}. The method constructs its update from the polar factor of the momentum matrix, which is approximated in practice using Newton--Schulz iterations \cite{bernstein2024old}. Recent work has also established convergence guarantees~\cite{li2025note,shen2025convergence}, studied the geometry underlying gradient orthogonalization~\cite{kovalev2025understanding,su2025isotropic}, and developed efficient matrix iterations for its implementation~\cite{amsel2026polar}.

The practical use of an optimization algorithm also requires deciding how long to run it. Stopping too early may leave substantial optimization error, while continuing after the required accuracy has been reached incurs unnecessary computational cost. Comparing different training durations may itself require several costly runs, which has motivated schedules that do not require the horizon to be fixed in advance~\cite{hagele2024scaling,defazio2024road}. However, these schedules do not tell us when to stop. One can monitor training and validation losses to make this decision, but repeated inspection may lead us to select an iteration at which the observed performance is unusually favorable. A statistical guarantee established for an iteration fixed in advance need not remain valid after such a selection~\cite{ramdas2023game}. This issue is also recognized in the Modded-NanoGPT optimization benchmark, which prohibits choosing a separate stopping point for each run based on its validation losses~\cite{moddednanogpt_optimbench_2026}. For a prescribed optimization accuracy, one can instead use a worst-case convergence bound to determine in advance how many iterations to run. This provides a valid guarantee, but does not account for the progress of the particular run and can require several orders of magnitude more iterations than needed~\cite{aolaritei2026beyond}. We would therefore like to use the observations from the run to determine when the required accuracy has been reached, with a statistical guarantee that remains valid at the selected stopping time.

To address this issue, the works~\cite{aolaritei2025stopping,aolaritei2026beyond} introduced a framework for statistically valid stopping in SGD, in which the algorithm uses its own observations both to generate iterates and to certify when the required optimization accuracy has been reached. The underlying perspective is to treat stochastic optimization as a \emph{sequential experiment}, with the iterates and stochastic gradients providing evidence about the unknown optimization error. This leads to the construction of \emph{trajectory-adaptive, anytime-valid confidence sequences}, i.e., observable bounds on a performance measure that depend on the realized trajectory and hold simultaneously over time with a prescribed confidence level. Their simultaneous validity allows the observations to determine when to stop without invalidating the guarantee, while their trajectory dependence allows the stopping decision to reflect the progress of the particular run. Each run can therefore be monitored until the required accuracy is certified, without fixing its duration in advance. These results are specific to SGD with convex or smooth nonconvex objectives~\cite{aolaritei2025stopping} and strongly convex objectives~\cite{aolaritei2026beyond}. More recently, \cite{bonnerjee2026general} showed that the ideas introduced in these two works apply more broadly to iterative stochastic algorithms whose performance measures satisfy a suitable one-step recursion. The existing stationarity analyses and guarantees, however, do not carry over to Muon and its variants. The difficulty stems from the nonlinear transformation of the momentum matrix, which itself combines stochastic gradients evaluated at different iterates. Even when the stochastic gradients are unbiased, this property is generally lost after the transformation. In fact, the resulting update need not even be a descent direction in expectation.

In this work, we extend the framework of certified stopping times to all stochastic optimization methods with transformed momentum, using the average gradient norm to measure progress toward stationarity. Since the true gradients are unavailable, we seek to bound this quantity using the observations generated by the algorithm. The momentum matrix provides a natural approximation to the true gradient at the current iterate, but combines noisy gradients evaluated at different iterates. We show that its recursion and the descent inequality allow the resulting approximation error to be controlled from the observed trajectory. Under sub-Gaussian noise or bounded conditional variance, this yields observable confidence sequences that can be updated recursively. The construction covers SGD with momentum, ideal Muon, Muon with a fixed number of Newton-Schulz iterations, constrained steepest descent, and regularized steepest descent \cite{crawshaw2025exploration}. Given valid bounds on smoothness, initial suboptimality, and gradient noise, the certificates are fully observable and can be updated without additional stochastic gradients or objective evaluations. For ideal Muon, we establish the known worst-case decay order, up to a logarithmic factor, for the expected size of these bounds, while favorable trajectories permit faster certification.

\subsection{Problem formulation}
\label{subsec:problem:form}

We consider stochastic optimization problems of the form
\[
\min_{W \in \R^{p \times q}} f(W),
\]
where $f : \R^{p \times q} \to \R$ is differentiable. Throughout, we assume that the following condition holds.

\begin{assumption}[Smoothness and lower boundedness]
\label{assump:smoothness}
The function $f$ is bounded below, with $f_\star \coloneqq \inf_{W \in \R^{p \times q}} f(W) > -\infty$, and has an $L$-Lipschitz gradient in the Frobenius norm, i.e., for some $L > 0$,
\[
\|\nabla f(W) - \nabla f(V)\|_F
\leq
L \|W - V\|_F, \qquad \forall W, V \in \R^{p \times q}.
\]
\end{assumption}

Assumption~\ref{assump:smoothness} does not require convexity or the existence of a minimizer. We study stochastic gradient methods that form a moving average of the stochastic gradients and use this average to determine the update direction. For a fixed measurable map $\Phi : \R^{p \times q} \to \R^{p \times q}$, the iterates are defined recursively by
\begin{equation}\label{eq:general-update}
M_t = (1 - a_t) M_{t - 1} + a_t G_t, \qquad D_t = \Phi(M_t), \qquad W_{t + 1} = W_t - \eta_t D_t, \qquad t \geq 1,
\end{equation}
and initialized from $W_1 \in \R^{p \times q}$ and $M_0 = 0$. Here, $G_t$ is a stochastic gradient at $W_t$, $\eta_t$ is the stepsize, and $a_t$ is the weight assigned to the new stochastic gradient. The map $\Phi$ specifies how the momentum matrix is transformed into an update direction. Different choices give SGD with momentum, Muon, and constrained or regularized steepest descent, as detailed below. We work with the natural filtration
\[
\cF_0 \coloneqq \sigma(W_1), \qquad \cF_t \coloneqq \sigma(W_1, G_1, \ldots, W_t, G_t), \qquad t \geq 1.
\]
Thus, $\cF_t$ contains the optimization trajectory observed through iteration $t$. Since $\Phi$ is fixed and measurable, $M_t$, $D_t$, and $W_{t + 1}$ are determined by the observations and parameters available at that iteration. The stochastic gradients are assumed to be conditionally unbiased.

\begin{assumption}[Unbiased stochastic gradients]
\label{assump:stochastic-gradients}
For every $t \geq 1$, the stochastic gradient $G_t$ satisfies
\[
\E[G_t \mid \cF_{t - 1}] = \nabla f(W_t).
\]
\end{assumption}

Further assumptions on the gradient noise will be stated with the corresponding results. We assume that the stepsize and momentum weight are selected using only information available before the corresponding stochastic gradient is observed.

\begin{assumption}[Predictable stepsizes and momentum weights]
\label{assump:predictability}
For every $t \geq 1$, the stepsize $\eta_t$ and momentum weight $a_t$ are $\cF_{t - 1}$-measurable and satisfy
\begin{equation}\label{eq:momentum-condition}
\eta_t > 0, \qquad 0 < a_t \leq \frac{1}{2}, \qquad \frac{1}{a_{t + 1}} - \frac{1}{a_t} \leq \frac{1}{2} \qquad \text{almost surely.}
\end{equation}
\end{assumption}

Assumption~\ref{assump:predictability} permits both deterministic and data-dependent parameter choices, provided they depend only on the past trajectory and satisfy~\eqref{eq:momentum-condition}. The last inequality limits the increase of $1/a_t$ between successive iterations and thus controls how quickly the weight assigned to new gradients can decrease. In particular, every constant choice $a_t \equiv a \in (0, 1/2]$ satisfies this condition. No upper bound or monotonicity condition is imposed on the stepsizes for the confidence-sequence guarantee.

The following examples specify the map $\Phi$ for the methods considered in this paper.

\begin{example}[SGD with momentum]
\label{ex:momentum-sgd}
The choice $\Phi(A) \coloneqq A$ gives SGD with momentum~\cite{sutskever2013importance}, written with the moving-average convention in~\eqref{eq:general-update}. The update is
\[
W_{t + 1} = W_t - \eta_t M_t.
\]
The Frobenius norm of the update is therefore $\eta_t \|M_t\|_F$. \hfill $\clubsuit$
\end{example}

\begin{example}[Ideal Muon]
\label{ex:ideal-muon}
Muon~\cite{jordan2024muon} transforms the momentum matrix by approximately orthogonalizing it. We call the version with an exact polar update \emph{ideal Muon}, as considered in~\cite{shen2025convergence}. If $A = U \Sigma V^\top$ is a compact singular value decomposition containing only the positive singular values, define $\polar(A) \coloneqq U V^\top$, with $\polar(0) \coloneqq 0$. The choice
\begin{equation}\label{eq:muon-update}
\Phi(A) \coloneqq \polar(A)
\end{equation}
replaces each positive singular value of the momentum matrix by one and leaves its zero singular values unchanged. The matrix $\polar(A)$ is a maximizer of $\langle A, D \rangle$ over matrices with $\|D\|_{\mathrm{op}} \leq 1$, where the operator norm is the largest singular value. Thus, the negative polar factor gives a steepest descent direction in the operator norm, with the momentum matrix in place of the gradient~\cite{bernstein2024old,kovalev2025understanding}. \hfill $\clubsuit$
\end{example}

\begin{example}[Muon with Newton--Schulz iterations]
\label{ex:newton-schulz-muon}
Computing a singular value decomposition of each momentum matrix at every iteration is costly in large-scale language-model training. Practical implementations of Muon therefore approximate the polar transformation using a fixed number of Newton--Schulz iterations, which rely on matrix multiplications that can be evaluated efficiently on GPUs~\cite{jordan2024muon}. Fix an integer $K \geq 1$ and a constant $\delta > 0$. With the coefficients $(c_1, c_3, c_5) = (3.4445, -4.7750, 2.0315)$ used in~\cite{jordan2024muon}, define, for an input matrix $A$,
\[
X_0 \coloneqq \frac{A}{\|A\|_F + \delta}, \qquad X_{k + 1} \coloneqq c_1 X_k + c_3 (X_k X_k^\top) X_k + c_5 (X_k X_k^\top)^2 X_k, \qquad 0 \leq k < K.
\]
Taking $\Phi(A) \coloneqq X_K$ uses this approximate polar transformation in~\eqref{eq:general-update}. The constant $\delta$ ensures that the normalization is defined also at $A = 0$. \hfill $\clubsuit$
\end{example}

\begin{example}[Constrained and regularized steepest descent]
\label{ex:regularized-steepest-descent}
For a fixed matrix norm $\|\cdot\|$, constrained steepest descent chooses the update direction by linear optimization over its unit ball~\cite{pethick2025training,kovalev2025understanding}. With momentum, this gives the formulation in~\cite[Proposition~3.1]{crawshaw2025exploration}, obtained by taking $\Phi$ to be a fixed measurable choice of maximizer in
\[
\Phi(A) \in \argmax_{\|D\| \leq 1} \langle A, D \rangle, \qquad \Phi(0) \coloneqq 0.
\]
The constraint ensures that $\|W_{t + 1} - W_t\| \leq \eta_t$. The Frobenius norm gives $\Phi(A) = A/\|A\|_F$ for $A \ne 0$, while the operator norm permits the choice $\Phi(A) = \polar(A)$ and recovers ideal Muon from Example~\ref{ex:ideal-muon}. 

For the same norm, regularized steepest descent with momentum~\cite[Proposition~3.2]{crawshaw2025exploration} is obtained by taking $\Phi$ to be a fixed measurable choice of minimizer in
\[
\Phi(A)
\in
\argmin_{D \in \R^{p \times q}} \left\{
    \frac{1}{2} \|D\|^2 - \langle A, D \rangle
\right\}.
\]
The Frobenius norm gives $\Phi(A) = A$ and recovers SGD with momentum from Example~\ref{ex:momentum-sgd}. For the operator norm, one such choice is
\[
\Phi(A) \coloneqq \|A\|_* \polar(A),
\]
where the nuclear norm $\|A\|_*$ is the sum of the singular values of $A$. This choice retains the polar direction of ideal Muon and scales it by the nuclear norm of the momentum. The same nuclear-norm scaling is used in the momentum-first PolarGrad method of~\cite[Section~3.3]{lau2025polargrad}. \hfill $\clubsuit$
\end{example}

Our goal is to provide \emph{anytime-valid, trajectory-adaptive guarantees} for the progress of the methods in~\eqref{eq:general-update}, following the framework introduced in \cite{aolaritei2025stopping,aolaritei2026beyond}. Since the objective need not be convex, we measure progress through first-order stationarity. Specifically, we consider the average gradient norm
\begin{equation}\label{eq:average-stationarity}
\frac{1}{t} \sum_{s=1}^t \|\nabla f(W_s)\|_F, \qquad t \geq 1.
\end{equation}
The gradient norm also arises in convergence analyses of Muon~\cite{shen2025convergence}. If~\eqref{eq:average-stationarity} is at most $\varepsilon$, then at least one of the first $t$ iterates has gradient norm at most $\varepsilon$, although this iterate need not be identifiable from the observations. The true gradients are unknown, so~\eqref{eq:average-stationarity} cannot be evaluated directly. We instead seek observable upper bounds that remain valid simultaneously over time.

\begin{definition}[Anytime-valid upper confidence sequence]
\label{def:upper-confidence-sequence}
For $\alpha \in (0, 1)$, a sequence of random variables $\{U_t(\alpha)\}_{t \geq 1}$ is an \emph{anytime-valid upper confidence sequence} for the average gradient norm at level $1 - \alpha$ if
\[
\Prob\left(
    \forall t \geq 1:\
    \frac{1}{t} \sum_{s=1}^t \|\nabla f(W_s)\|_F
    \leq
    U_t(\alpha)
\right)
\geq
1 - \alpha.
\]
\end{definition}

When $U_t(\alpha)$ is observable at time $t$, this simultaneous guarantee allows the bound to be monitored continuously and evaluated at a time selected from the observed trajectory without invalidating coverage. To construct such a confidence sequence, we assume that a valid Lipschitz constant $L$ in Assumption~\ref{assump:smoothness} is known, together with a constant $\Delta \geq 0$ satisfying
\begin{equation}\label{eq:initial-suboptimality}
f(W_1) - f_\star \leq \Delta \qquad \text{almost surely.}
\end{equation}
Each construction additionally uses a known bound on the gradient noise, specified in Section~\ref{sec:confidence-sequence}. The value $f_\star$, the objective values along the trajectory, and the true gradients are not assumed known. Throughout, \emph{fully observable} means computable from these supplied bounds and the observed optimization trajectory.

An observable confidence sequence induces a stopping rule for any prescribed accuracy. Suppose that $\{U_t(\alpha)\}_{t \geq 1}$ satisfies Definition~\ref{def:upper-confidence-sequence} and that $U_t(\alpha)$ is $\cF_t$-measurable for every $t \geq 1$. For a target accuracy $\varepsilon > 0$, define
\begin{equation}\label{eq:stopping-time}
\tau_\varepsilon(\alpha)
\coloneqq
\inf\left\{t \geq 1:\ U_t(\alpha) \leq \varepsilon\right\},
\end{equation}
with the convention $\inf\varnothing \coloneqq \infty$. Consequently, $\tau_\varepsilon(\alpha)$ is a stopping time with respect to $\{\cF_t\}_{t \geq 0}$. When finite, it is the first iteration at which the observed trajectory certifies the prescribed average-stationarity requirement.

\begin{proposition}[Certified stopping rule]
\label{prop:certified-stopping-rule}
Fix $\alpha \in (0, 1)$ and $\varepsilon > 0$. If $\{U_t(\alpha)\}_{t \geq 1}$ satisfies Definition~\ref{def:upper-confidence-sequence} and $U_t(\alpha)$ is $\cF_t$-measurable for every $t \geq 1$, then
\[
\Prob\left(
    \{\tau_\varepsilon(\alpha) < \infty\}
    \cap
    \left\{
        \frac{1}{\tau_\varepsilon(\alpha)}
        \sum_{s=1}^{\tau_\varepsilon(\alpha)} \|\nabla f(W_s)\|_F
        > \varepsilon
    \right\}
\right)
\leq
\alpha.
\]
Thus, with probability at least $1 - \alpha$, whenever the stopping time is finite, the trajectory satisfies the prescribed average-stationarity requirement.
\end{proposition}

The result follows immediately from Definition~\ref{def:upper-confidence-sequence}. We therefore omit the proof and refer to \cite[Theorem~3.1]{aolaritei2025stopping}, where the same stopping-time argument is carried out.

%--------------------------------------------------------------------------------

\subsection{Contributions}
\label{subsec:contributions}

Our main contributions can be summarized as follows:

\begin{itemize}
\item[(i)] \textbf{General trajectory-adaptive confidence sequences.} We construct recursive upper confidence sequences for the average Frobenius and nuclear norms of the gradient for the methods in~\eqref{eq:general-update}. The construction exploits the momentum and update dynamics, retaining the observed gradient discrepancies, momentum matrices, and updates. It allows predictable stepsizes and momentum weights satisfying~\eqref{eq:momentum-condition}. We treat conditionally sub-Gaussian noise and bounded conditional variance using the same recursions, with different initializations. Given the supplied problem bounds, the certificates are fully observable and can be maintained with a fixed number of additional scalars, without additional stochastic gradients or objective evaluations (Section~\ref{sec:confidence-sequence}).

\item[(ii)] \textbf{Worst-case and trajectory-dependent decay for ideal Muon.} We then quantify the decay of these confidence bounds for ideal Muon. With a deterministic initial point and a uniform bound on the total conditional variance of the gradient noise, we establish $\mathcal O((1 + \log t)t^{-1/4})$ decay of the expected upper confidence bounds under the schedules in~\eqref{eq:rate-schedule}, for fixed problem parameters and confidence level. These schedules do not require a target horizon, and the decay agrees with existing rates for the expected average gradient norm up to a logarithmic factor. The bounds can decrease faster along favorable trajectories. In particular, under the same schedules, they are $\mathcal O(t^{-1/2})$ on every trajectory satisfying $\sum_{s=1}^{\infty} \|G_s\|_F^2 < \infty$. This faster decay can occur with nonzero stochastic gradients and full-rank momentum at every iteration (Section~\ref{sec:muon}).
\end{itemize}

%--------------------------------------------------------------------------------

\subsection{Related work}
\label{subsec:relted-work}

We first discuss the use of confidence sequences in stochastic optimization. We then review related optimization methods and existing guarantees for Muon and its variants.

\medskip
\noindent\textbf{Anytime-valid inference and stochastic optimization.}
Confidence sequences date back to the works \cite{darling1967confidence,robbins1970boundary,lai1976confidence}. These ideas have seen a revival over the past decade~\citep{howard2020time,howard2021time,waudby2024estimating,orabona2023tight}, with confidence sequences becoming a central tool in the field now known as anytime-valid sequential inference~\citep{ramdas2023game}. At the intersection with stochastic optimization, \cite{aolaritei2025stopping} introduced \emph{trajectory-adaptive confidence sequences} and \emph{statistically valid stopping rules} for convex and smooth nonconvex SGD, with guarantees for suboptimality and stationarity, respectively. \cite{aolaritei2026beyond} subsequently developed recursive confidence sequences for strongly convex SGD, controlling the last-iterate squared distance to the optimizer and the suboptimality of a weighted average. Their empirical Bernstein constructions adapt to the observed stochastic gradients while retaining the optimal $1/t$ worst-case decay rate up to iterated-logarithmic factors. More recently, \cite{bonnerjee2026general} showed that the ideas introduced in these two works apply more broadly to TD learning, Q-learning, and Oja's algorithm, and developed betting-based confidence bounds within this approach.

\medskip
\noindent\textbf{Muon and spectral optimization algorithms.} Muon~\cite{jordan2024muon} and its variants have outperformed Adam or AdamW in several language model pretraining experiments, with gains that depend on the model size and training setup~\cite{wang2026muon1,wen2026fantastic,semenov2025benchmarking}.
As shown in Example~\ref{ex:regularized-steepest-descent}, ideal Muon is a special case of constrained steepest descent with momentum in the operator norm. More generally, constrained steepest descent with momentum can be formulated in terms of linear optimization over the unit ball of the chosen norm~\cite{crawshaw2025exploration}. In the regularized case, the resulting direction is scaled by the dual norm of the momentum. Related work has studied norm-constrained updates, matrix preconditioning, spectral gradient descent, and gradient orthogonalization~\cite{pethick2025training,gupta2018shampoo,vasudeva2025on,tuddenham2022orthogonalising}.
The polar transformation in ideal Muon is a matrix analogue of the sign function in signSGD~\cite{bernstein2018signsgd}, since the two coincide for nonzero scalar inputs. The polar factor can also be obtained by applying the two-sided Shampoo transformation~\cite{gupta2018shampoo} to the momentum matrix without accumulation or damping, using pseudoinverses when necessary. In practice, the polar factor can be approximated by polynomial iterations such as Newton-Schulz and Polar Express~\cite{bernstein2024old,amsel2026polar}. For nonsmooth nonconvex objectives, \cite{li2026muon} analyze a variant of Muon that benefits from the smoothing effect of a finite number of Newton--Schulz iterations. In Section~\ref{sec:confidence-sequence}, we allow the update direction to be any fixed measurable function of the momentum matrix. In particular, our confidence sequences apply when we take its polar factor, approximate this factor with a fixed number of Newton-Schulz iterations, or take the sign of each entry.

\medskip
\noindent\textbf{Convergence and statistical analysis of Muon.} Recent work has studied the stability of non-Euclidean gradient methods and compared the decrease in the objective obtained with spectral and Euclidean gradient steps~\cite{islamov2026non,davis2025spectral}. Several works bound the expected average gradient norm for Muon and its variants. Some use the Frobenius norm~\cite{chang2025convergence,huang2026mimuon,li2025note}, as in~\eqref{eq:average-stationarity}, while others use the nuclear norm~\cite{hubler2026free,kim2026convergence,sato2025convergence,shen2025convergence}. 
The latter arises naturally from the duality between the operator and nuclear norms~\cite{shulgin2026quadratic}. 
Under suitable smoothness and noise assumptions, choosing the stepsize and momentum weight for a fixed horizon $T$ can yield a rate of $\mathcal O(T^{-1/4})$~\cite{huang2026mimuon,hubler2026free,kim2026convergence,shen2025convergence}.
For smooth objectives, \cite{li2026muon} bound the expected nuclear norm of the gradient at a randomized output. Other work has related Muon with weight decay to stationarity under an operator-norm constraint~\cite{chen2025muon} and studied the decrease in the objective along the polar direction for quadratic problems~\cite{shulgin2026quadratic}.
Since we use the observed trajectory to decide when to stop, we are particularly interested in schedules that do not require a target horizon. For ideal Muon, the horizon-free analysis in~\cite{chang2025convergence} gives an $\mathcal O((1 + \log T) T^{-1/4})$ bound on the expected average Frobenius norm of the gradient. In Proposition~\ref{prop:confidence-sequence-rate}, we obtain the same rate for the expected size of our observable upper confidence bound on this average.
Under suitable matrix smoothness and noise assumptions, \cite{yu2026sign} obtain an $\mathcal O(T^{-1/4})$ bound on the expected average nuclear norm of the gradient in the finite-variance case, with no explicit dependence on the matrix dimensions. For the expected minimum nuclear norm of the gradient along the trajectory, \cite{tao2026and} establish matching upper and lower complexity bounds for the versions of Muon and SGD they consider. Under operator-norm smoothness and a matrix bound on the conditional second moment of the gradient noise, they identify regimes in which Muon requires fewer stochastic gradient evaluations than SGD in the worst case.
The effect of using finitely many Newton--Schulz iterations has been studied on deterministic quadratic problems~\cite{shulgin2026quadratic} and in stochastic optimization~\cite{chang2025convergence,kim2026convergence,li2026muon}. For nonsmooth nonconvex objectives, \cite{jiang2026adaptive} develop two related methods, Pion and Leon, based on different smoothings of the nuclear norm.
Under stronger assumptions, variance reduction in the momentum update can yield stationarity guarantees of order $T^{-1/3}$ for Muon and related methods~\cite{qian2025muon,khirirat2025better,kovalev2025non}. The horizon-free analysis of variance-reduced Muon in~\cite{chang2025convergence} recovers this rate up to a logarithmic factor. In the constrained setting, \cite{sfyraki2026lions} obtain an $\mathcal O(T^{-1/3})$ bound on the expected Frank-Wolfe gap.
For smooth star-convex objectives, \cite{shen2025convergence} establish last-iterate suboptimality bounds for a simplified version of Muon under a boundedness assumption on the iterates. For convex Lipschitz objectives, however, Muon can fail to converge~\cite{parshakova2026muon}.
Recent work has also examined the implicit bias of Muon and spectral descent on separable multiclass data~\cite{fan2026implicit} and the generalization properties of Muon and related methods~\cite{huang2026mimuon,vasudeva2025on}. For high-dimensional least-squares problems, \cite{paquette2026phases} use random matrix theory to study the behavior of stochastic Muon. A simplified version of Muon has also been analyzed for in-context learning and symmetric matrix factorization~\cite{ma2026preconditioning}. In our experiments, we consider a stochastic version of the latter problem.

%--------------------------------------------------------------------------------

\subsection{Organization and notation}
\label{subsec:organization-notation}

\noindent\textbf{Organization.} Section~\ref{sec:confidence-sequence} constructs general confidence sequences under sub-Gaussian noise and under bounded conditional variance. Section~\ref{sec:muon} studies their worst-case decay and trajectory adaptivity for ideal Muon. Section~\ref{sec:experiments} evaluates the confidence sequences numerically.

\medskip
\noindent\textbf{Notation.}
For matrices $A, B \in \R^{p \times q}$, we use the Frobenius inner product $\inner{A}{B} \coloneqq \operatorname{tr}(A^\top B)$ and the Frobenius norm $\norm{A}_F \coloneqq \sqrt{\inner{A}{A}}$. We write $r \coloneqq \min\{p, q\}$. The nuclear norm $\norm{A}_*$ is the sum of the singular values of $A$, and the operator norm $\norm{A}_{\mathrm{op}}$ is its largest singular value. In particular, $\norm{A}_F \le \norm{A}_* \le \sqrt{r}\,\norm{A}_F$. The rank $\rank(A)$ is the number of positive singular values. For ideal Muon, with the polar convention in~\eqref{eq:muon-update},
\begin{equation}
\label{eq:polar-identities}
    \inner{M_t}{\polar(M_t)}
    =
    \norm{M_t}_*,
    \qquad
    \norm{\polar(M_t)}_F^2
    =
    \rank(M_t)
    \le r,
    \qquad
    \norm{\polar(M_t)}_{\mathrm{op}}
    \le 1.
\end{equation}
These identities reflect the duality between the nuclear norm and the operator norm underlying the polar update, as discussed in~\cite{bernstein2024old,kovalev2025understanding}. For $x \in \R$, we write $[x]_+ \coloneqq \max\{x, 0\}$. A process indexed by $t$ is called predictable if its value at time $t$ is $\cF_{t - 1}$-measurable.

%--------------------------------------------------------------------------------
%--------------------------------------------------------------------------------
%--------------------------------------------------------------------------------

\section{General Confidence Sequences}
\label{sec:confidence-sequence}

In this section, we construct observable confidence sequences for the methods defined by~\eqref{eq:general-update}. We first consider conditionally sub-Gaussian gradient noise and then replace this condition by a bound on the conditional variance, allowing for heavier-tailed noise with finite variance. The two constructions use the same recursions and differ only in their initialization and their dependence on the confidence level.

%--------------------------------------------------------------------------------

\subsection{Sub-Gaussian noise}
\label{subsec:construction-validity}

We begin with the following condition on the stochastic gradient noise.

\begin{assumption}[Conditional sub-Gaussian noise]
\label{assump:subgaussian-noise}
There exists a known constant $\sigma > 0$ such that, for every $t \geq 1$, every $\lambda \in \R$, and every $\cF_{t - 1}$-measurable matrix $V \in \R^{p \times q}$,
\begin{equation}\label{eq:cond-subg-noise}
\E\left[\exp\big(\lambda \langle V, G_t - \nabla f(W_t) \rangle\big) \middle| \cF_{t - 1}\right]
\leq
\exp\left(\frac{\lambda^2 \sigma^2 \|V\|_F^2}{2}\right), \qquad \text{almost surely.}
\end{equation}
\end{assumption}

% \ben{How hard would it be to replace $\sigma_2 \normof{V}^2_F$ by $\trace (\Sigma V V^T)$ or sth like that (for a positive matrix $\Sigma$). It seems to be more standard in the literature, it might deserve a remark}

Assumption~\ref{assump:subgaussian-noise} allows the conditional distribution of the gradient noise to vary along the trajectory. It is satisfied, for example, by conditionally Gaussian noise with covariance bounded above by $\sigma^2 I$ after vectorization. It also holds whenever $\|G_t\|_F \leq H$ almost surely for some $H > 0$, in which case one may take $\sigma^2 = H^2$ by the conditional Hoeffding lemma~\cite{hoeffding1963probability}. 
A uniform bound on the stochastic gradients is not otherwise required.

We construct an upper confidence sequence from the stochastic gradients, momentum matrices, and updates already computed by the algorithm. The construction applies to every parameter sequence satisfying Assumption~\ref{assump:predictability}, \emph{without specifying a target horizon}. Fix $\alpha \in (0, 1)$, set $S_0 \coloneqq 0$, and initialize
\begin{equation}\label{eq:certificate-initialization}
C_0(\alpha) \coloneqq \left(\frac{4}{a_1} - 2\right) L \Delta + 8 \sigma^2 \log(1/\alpha), \qquad B_0(\alpha) \coloneqq 2 L \Delta + 4 \sigma^2 \log(1/\alpha).
\end{equation}
Use the convention $W_0 \coloneqq W_1$, so that the term $\|W_1 - W_0\|_F^2$ vanishes. For every $t \geq 1$, after observing $G_t$ and computing $M_t$ and $D_t = \Phi(M_t)$, define recursively
\begin{align}\label{eq:observable-recursion}
S_t &\coloneqq S_{t - 1} + \|M_t - L \eta_t D_t\|_F, \notag \\
C_t(\alpha) &\coloneqq C_{t - 1}(\alpha) + 2 a_t \|G_t - M_{t - 1}\|_F^2 + \frac{4 L^2}{a_t^2} \|W_t - W_{t - 1}\|_F^2
- 2 L \eta_t \langle M_t, D_t \rangle + 2 L^2 \eta_t^2 \|D_t\|_F^2, \notag \\
B_t(\alpha) &\coloneqq B_{t - 1}(\alpha) + \big(a_t^2 + 2(1 - a_t)^2\big) \|G_t - M_{t - 1}\|_F^2
- 2 L \eta_t \langle M_t, D_t \rangle + 2 L^2 \eta_t^2 \|D_t\|_F^2,
\end{align}
and define the upper bound
\begin{equation}\label{eq:observable-confidence-sequences}
U_t(\alpha)
\coloneqq
\frac{S_t}{t} + \sqrt{\frac{[\min\{C_t(\alpha), B_t(\alpha)\}]_+}{t}}.
\end{equation}

The quantity $S_t/t$ averages the norms of the corrected momentum matrices $M_s - L \eta_s D_s$. We will show that, with probability at least $1 - \alpha$, it differs from the average gradient norm by at most $\sqrt{[\min\{C_t(\alpha), B_t(\alpha)\}]_+/t}$ simultaneously over time. The positive part ensures that this expression is well defined on every sample path. The following theorem establishes the upper confidence bound.

\begin{theorem}[Observable confidence sequence for average stationarity]
\label{thm:observable-confidence-sequence}
Consider the iteration~\eqref{eq:general-update} under Assumptions~\ref{assump:smoothness}--\ref{assump:predictability} and~\ref{assump:subgaussian-noise}, and let $\Delta$ satisfy~\eqref{eq:initial-suboptimality}. Then, for every $\alpha \in (0, 1)$, the observable process $\{U_t(\alpha)\}_{t \geq 1}$ defined in~\eqref{eq:certificate-initialization}--\eqref{eq:observable-confidence-sequences} satisfies
\[
\Prob\left(\forall t \geq 1:\ \frac{1}{t} \sum_{s=1}^t \|\nabla f(W_s)\|_F \leq U_t(\alpha)\right)
\geq
1 - \alpha.
\]
\end{theorem}

As soon as the parameters $L$, $\sigma^2$, and $\Delta$ are known, the upper bound $U_t(\alpha)$ can be evaluated from the observed trajectory, without additional stochastic gradients or objective evaluations. Theorem~\ref{thm:observable-confidence-sequence} therefore gives an observable stopping rule through Proposition~\ref{prop:certified-stopping-rule}.

The proof of Theorem~\ref{thm:observable-confidence-sequence}, presented in the Appendix, combines descent-type inequalities with control of the momentum error, which is standard in the analyses of normalized SGD~\cite{cutkosky2020momentum} and Muon~\cite{li2025note,kovalev2025understanding,shen2025convergence,chang2025convergence}. The correction $M_t - L \eta_t D_t$ is chosen so that the inner products involving the true gradient cancel when the squared approximation error is combined with the smoothness inequality. The remaining update terms depend only on $\langle M_t, D_t \rangle$ and $\|D_t\|_F^2$, which are observable. The stochastic error is controlled simultaneously over time using an exponential supermartingale and Ville's inequality~\cite{ville1939,howard2020time}. The momentum recursion absorbs the squared-error term in the resulting bound.

The construction specializes to the methods introduced in Subsection~\ref{subsec:problem:form}. The initialization and the gradient-discrepancy terms remain unchanged. For each method, we describe the contributions of its update direction, with all quantities evaluated along the corresponding trajectory.
\begin{itemize}
    \item[(i)] \emph{SGD with momentum.} For $D_t = M_t$,
    \[
    \|M_t - L \eta_t D_t\|_F = |1 - L \eta_t| \|M_t\|_F, \qquad \langle M_t, D_t \rangle = \|M_t\|_F^2, \qquad \|D_t\|_F^2 = \|M_t\|_F^2.
    \]
    
    \item[(ii)] \emph{Ideal Muon.} For $D_t = \polar(M_t)$,
    \[
    \langle M_t, D_t \rangle = \|M_t\|_*, \qquad \|D_t\|_F^2 = \rank(M_t).
    \]
    
    \item[(iii)] \emph{Muon with Newton--Schulz iterations.} Let $D_t$ be the computed direction from Example~\ref{ex:newton-schulz-muon}. Substituting this direction into~\eqref{eq:observable-recursion} requires neither a singular value decomposition nor a bound on its error relative to the exact polar factor.
    
    \item[(iv)] \emph{Constrained steepest descent.} If $D_t$ solves the constrained maximization problem in Example~\ref{ex:regularized-steepest-descent}, then $\|D_t\| \leq 1$ and $\langle M_t, D_t \rangle \geq 0$, where $\|\cdot\|$ is the constraint norm. The operator-norm choice $D_t = \polar(M_t)$ gives the ideal Muon specialization in item (ii).
    
    \item[(v)] \emph{Regularized steepest descent.} If $D_t$ solves the regularized minimization problem with norm $\|\cdot\|$ in Example~\ref{ex:regularized-steepest-descent}, then
    \[
    \langle M_t, D_t \rangle = \|D_t\|^2.
    \]
    For the operator norm, the choice $D_t = \|M_t\|_* \polar(M_t)$ gives
    \[
    \langle M_t, D_t \rangle = \|M_t\|_*^2, \qquad \|D_t\|_F^2 = \|M_t\|_*^2 \rank(M_t).
    \]
\end{itemize}

For SGD with momentum and operator-norm regularized steepest descent, the Frobenius norm of the update tends to zero as the momentum matrix tends to zero, with the stepsize fixed. For ideal Muon, it equals $\eta_t \sqrt{\rank(M_t)}$, regardless of the magnitude of the positive singular values. The rate at which the confidence bound decreases also depends on the stepsizes, momentum weights, and observed trajectory. We study this rate for ideal Muon in the next section.

\begin{remark}[Trajectory dependence]
\label{rem:trajectory-dependence}
The two recursions in~\eqref{eq:observable-recursion} retain different information about the trajectory. In $C_t(\alpha)$, the term $2 a_t \|G_t - M_{t - 1}\|_F^2$ records the discrepancy between the new stochastic gradient and the preceding momentum, while $\frac{4 L^2}{a_t^2} \|W_t - W_{t - 1}\|_F^2$ accounts, through smoothness, for the change in the true gradient between successive iterates. The process $B_t(\alpha)$ avoids this displacement term by using a different weight on the observed discrepancy. Its positive contribution satisfies
\begin{equation}\label{eq:observed-momentum-discrepancy}
\big[a_t^2 + 2(1 - a_t)^2\big] \|G_t - M_{t - 1}\|_F^2
=
\|M_t - M_{t - 1}\|_F^2 + 2 \|G_t - M_t\|_F^2.
\end{equation}
Thus, $B_t(\alpha)$ accounts directly for the movement of the momentum and its discrepancy from the new stochastic gradient. Which process is smaller depends on the observed trajectory (see Section~\ref{sec:experiments} for visualizations). Both recursions contain the contribution $-2 L \eta_t \langle M_t, D_t \rangle$ from the descent argument and the term $2 L^2 \eta_t^2 \|D_t\|_F^2$ accounting for the squared Frobenius norm of the update. The first contribution is nonpositive when $\langle M_t, D_t \rangle \geq 0$, which is the case for all the constrained and regularized steepest descent algorithms (Example~\ref{ex:regularized-steepest-descent}), including ideal Muon, although this sign condition is not required for validity. Thus, both the momentum and the chosen update direction enter the construction of the certificate itself. The known variance proxy $\sigma^2$ appears explicitly only in the initialization. Subsequent updates depend on $L$ and the observed optimization trajectory. \hfill $\clubsuit$
\end{remark}

\begin{remark}[Storage and computation]
\label{rem:storage-computation}
Beyond the algorithm's working state and iteration counter, the Frobenius certificate can be maintained with only four additional scalars, independently of the number of iterations. Indeed, for $t \geq 2$, the update in~\eqref{eq:general-update} gives
\begin{equation}\label{eq:stored-displacement}
\|W_t - W_{t - 1}\|_F^2 = \eta_{t - 1}^2 \|D_{t - 1}\|_F^2.
\end{equation}
Thus, the preceding squared update norm can be stored as a single scalar, initialized to zero, alongside $S_t$, $C_t(\alpha)$, and $B_t(\alpha)$. The discrepancy $\|G_t - M_{t - 1}\|_F^2$ is evaluated before overwriting the momentum and is used in both recursions. The remaining terms require only inner products and Frobenius norms of the matrices already available at the current iteration. No previous iterate is needed. \hfill $\clubsuit$
\end{remark}

We next consider the average nuclear norm of the gradient. This criterion reflects the duality between the nuclear norm and the operator norm underlying the polar update~\cite{shulgin2026quadratic} and also appears in convergence analyses of Muon~\cite{shen2025convergence,kim2026convergence,sato2025convergence}. Using the same processes $C_t(\alpha)$ and $B_t(\alpha)$, initialize $S_0^* \coloneqq 0$ and, for every $t \geq 1$, define
\begin{equation}\label{eq:nuclear-observable-recursion}
S_t^* \coloneqq S_{t - 1}^* + \|M_t - L \eta_t D_t\|_*, \qquad U_t^*(\alpha) \coloneqq \frac{S_t^*}{t} + \sqrt{\frac{r [\min\{C_t(\alpha), B_t(\alpha)\}]_+}{t}}.
\end{equation}

\begin{corollary}[Observable confidence sequence for nuclear-norm stationarity]
\label{cor:nuclear-confidence-sequence}
Under the assumptions of Theorem~\ref{thm:observable-confidence-sequence}, for every $\alpha \in (0, 1)$,
\[
\Prob\left(\forall t \geq 1:\ \frac{1}{t} \sum_{s=1}^t \|\nabla f(W_s)\|_* \leq U_t^*(\alpha)\right)
\geq
1 - \alpha.
\]
\end{corollary}

The factor $\sqrt r$ arises from the inequality $\|A\|_* \leq \sqrt r \|A\|_F$ and affects only the approximation error bound. The Frobenius and nuclear bounds hold on a single event of probability at least $1 - \alpha$, so both criteria may be monitored along the same trajectory without splitting the error probability. Monitoring the nuclear criterion requires only the additional stored scalar $S_t^*$. Evaluating its increments may require an additional singular value decomposition, depending on the update map. For ideal Muon, the singular values of $M_t$ suffice if they have already been obtained to compute the exact polar map.

\begin{remark}[Lower confidence bound]
\label{rem:lower-confidence-bound}
The argument underlying Theorem~\ref{thm:observable-confidence-sequence} controls the absolute difference between $S_t/t$ and the average gradient norm. Consequently, the process
\begin{equation}\label{eq:observable-lower-confidence-sequence}
\underline{U}_t(\alpha)
\coloneqq
\left[\frac{S_t}{t} - \sqrt{\frac{[\min\{C_t(\alpha), B_t(\alpha)\}]_+}{t}}\right]_+, \qquad t \geq 1,
\end{equation}
is a lower confidence bound on the same event of probability at least $1 - \alpha$, simultaneously over time. It requires no additional observations or stored quantities. \hfill $\clubsuit$
\end{remark}

%--------------------------------------------------------------------------------

\subsection{Beyond sub-Gaussian noise}
\label{subsec:finite-variance}

We now replace the sub-Gaussian condition by a uniform bound on the conditional variance. This allows for heavier-tailed gradient noise, as long as its conditional variance remains bounded. 

\begin{assumption}[Bounded conditional variance]
\label{assump:finite-variance-noise}
There exists a known constant $\sigma > 0$ such that, for every $t \geq 1$ and every $\cF_{t - 1}$-measurable matrix $V \in \R^{p \times q}$,
\begin{equation}\label{eq:directional-conditional-variance}
\E\left[\langle V, G_t - \nabla f(W_t) \rangle^2 \middle| \cF_{t - 1}\right]
\leq
\sigma^2 \|V\|_F^2 \qquad \text{almost surely.}
\end{equation}
\end{assumption}
Here, $\sigma^2$ bounds the conditional variance of the gradient noise in each direction. Assumption~\ref{assump:subgaussian-noise} implies Assumption~\ref{assump:finite-variance-noise} with the same constant, but the converse need not hold. The latter also permits noise with infinite higher moments. A uniform bound on the total conditional variance is sufficient for~\eqref{eq:directional-conditional-variance}, although a smaller directional bound may be available. Neither independence across iterations nor a uniform bound on the stochastic gradients is required. Uniform second-moment bounds also appear in convergence analyses of Muon~\cite{shen2025convergence,pethick2025training,li2025note,chen2025muon,hubler2026free}. 

Fix $\alpha \in (0, 1)$. We retain the recursions in~\eqref{eq:observable-recursion}, \emph{replacing their initializations} by
\begin{equation}\label{eq:finite-variance-initialization}
C_0(\alpha) \coloneqq \left(\frac{4}{a_1} - 2\right) L \Delta + 16 \sigma^2 \left(\frac{1}{\alpha} - 1\right), \qquad B_0(\alpha) \coloneqq 2 L \Delta + 8 \sigma^2 \left(\frac{1}{\alpha} - 1\right).
\end{equation}
As before, $S_0 = 0$ and $W_0 = W_1$. Throughout this subsection, $\sigma$ denotes the constant in Assumption~\ref{assump:finite-variance-noise}, and $C_t(\alpha)$, $B_t(\alpha)$, and the associated confidence bounds refer to~\eqref{eq:finite-variance-initialization}. In particular, $U_t(\alpha)$ is still defined by~\eqref{eq:observable-confidence-sequences}. The following proposition states the resulting upper confidence guarantee.

\begin{proposition}[Observable confidence sequence under bounded conditional variance]
\label{prop:finite-variance-confidence-sequence}
Consider the iteration~\eqref{eq:general-update} under Assumptions~\ref{assump:smoothness}--\ref{assump:predictability} and~\ref{assump:finite-variance-noise}, and let $\Delta$ satisfy~\eqref{eq:initial-suboptimality}. Then, for every $\alpha \in (0, 1)$, the observable process $\{U_t(\alpha)\}_{t \geq 1}$ defined in~\eqref{eq:observable-confidence-sequences} with initialization~\eqref{eq:finite-variance-initialization} satisfies
\[
\Prob\left(\forall t \geq 1:\ \frac{1}{t} \sum_{s=1}^t \|\nabla f(W_s)\|_F \leq U_t(\alpha)\right)
\geq
1 - \alpha.
\]
\end{proposition}

For each algorithm, the confidence bounds can be evaluated recursively with the same stored quantities as in the sub-Gaussian setting. With the new initialization, the cumulative squared-error bound also gives the nuclear upper bound in~\eqref{eq:nuclear-observable-recursion} and the lower bound in Remark~\ref{rem:lower-confidence-bound}. These bounds hold on a common event of probability at least $1 - \alpha$, so Proposition~\ref{prop:certified-stopping-rule} continues to apply.

The proof, presented in the Appendix, uses the Dubins--Savage inequality~\cite{dubins1965tchebycheff}, in the form stated in~\cite[Lemma~1]{wang2023catoni}, to control the stochastic error simultaneously over time using conditional second moments alone. The momentum and descent arguments remain unchanged.

The confidence contributions in~\eqref{eq:finite-variance-initialization} depend on $\alpha$ through $\alpha^{-1} - 1$, compared with the sub-Gaussian dependence $\log(1/\alpha)$ in~\eqref{eq:certificate-initialization}. Thus, the weaker noise assumption gives a larger confidence contribution for the same value of $\sigma$. This polynomial dependence on $1/\alpha$ is specific to our construction. Note that confidence sequences for mean estimation under a conditional variance bound can achieve sharper dependence on the confidence level~\cite{wang2023catoni}.

%--------------------------------------------------------------------------------
%--------------------------------------------------------------------------------
%--------------------------------------------------------------------------------

\section{Analysis of the Confidence Sequences for Muon}
\label{sec:muon}

We now study the confidence sequences of Section~\ref{sec:confidence-sequence} for ideal Muon, i.e., with $D_t = \polar(M_t)$. We first establish the worst-case decay of the upper confidence bounds under stepsizes and momentum weights specified without a target horizon. We then show how the observed trajectory can lead to faster certification and explain the role of each of the two recursions. In this section, we present the sub-Gaussian results and give the extension to bounded conditional variance in a closing remark.

For the analyses of both subsections, we use a common choice of stepsizes and momentum weights. Let $\Delta > 0$ satisfy~\eqref{eq:initial-suboptimality} and fix a tuning parameter $v > 0$. Define the time offset
\begin{equation}\label{eq:rate-time-offset}
t_0 \coloneqq \left(\frac{16 \sqrt{L \Delta}}{v} + \frac{v}{\sqrt{L \Delta}}\right)^2,
\end{equation}
and take
\begin{equation}\label{eq:rate-schedule}
a_t \coloneqq \frac{\sqrt{L \Delta}}{v \sqrt{t + t_0}}, \qquad \eta_t \coloneqq \frac{\Delta^{3/4}}{L^{1/4} \sqrt{r v} (t + t_0)^{3/4}}, \qquad t \geq 1.
\end{equation}
The dependence on $L$, $\Delta$, $v$, and $r$ follows the fixed-horizon parameter choices in~\cite[Corollary~4.2]{shen2025convergence}, with the horizon replaced by $t + t_0$. The same powers of time also appear in the horizon-free Muon analysis of~\cite[Theorem~6 and Remark~7]{chang2025convergence}. The offset $t_0$ is meant to ensure that Assumption~\ref{assump:predictability} holds from the first iteration. Positive choices of $\Delta$ and $v$ are allowed even when the true initial gap or gradient noise vanishes.

\subsection{Worst-case decay rate}
\label{subsec:worst-case-decay}

For the rate analysis, take $W_1$ to be deterministic and require that the parameter $v$ satisfy
\begin{equation}\label{eq:total-conditional-variance}
\E\left[\|G_t - \nabla f(W_t)\|_F^2 \middle| \cF_{t - 1}\right]
\leq
v^2 \qquad \text{almost surely, for every } t \geq 1.
\end{equation}
The quantity $v^2$ bounds the total conditional variance of the gradient noise, whereas $\sigma^2$ controls its tails in each direction. Assumption~\ref{assump:subgaussian-noise} implies~\eqref{eq:total-conditional-variance} whenever $v^2 \geq p q \sigma^2$, although a smaller valid bound may be available. The bound $v$ is only used to choose the stepsizes and momentum weights. 
% Once these are fixed, it is not an additional input to the confidence sequence.

\begin{proposition}[Worst-case decay of the upper confidence bound]
\label{prop:confidence-sequence-rate}
Suppose Assumptions~\ref{assump:smoothness}, \ref{assump:stochastic-gradients}, and~\ref{assump:subgaussian-noise} hold. Consider ideal Muon with deterministic $W_1$ and the parameters in~\eqref{eq:rate-time-offset}--\eqref{eq:rate-schedule}, where $\Delta > 0$ satisfies~\eqref{eq:initial-suboptimality} and $v > 0$ satisfies~\eqref{eq:total-conditional-variance}. Then there exists a universal constant $K > 0$ such that, for every $\alpha \in (0, 1)$ and every integer $t \geq t_0$,
\begin{equation}\label{eq:frobenius-certificate-rate}
\E[U_t(\alpha)]
\leq
K \left(\frac{r^2 L \Delta v^2}{t}\right)^{1/4} \left[1 + \log\left(1 + \frac{t}{t_0}\right)\right]
+ \sigma \sqrt{\frac{8 \log(1/\alpha)}{t}}.
\end{equation}
\end{proposition}

Proposition~\ref{prop:confidence-sequence-rate} bounds the expected size of the observable upper confidence bound. For fixed problem parameters and confidence level, its leading term decreases as $t^{-1/4}$ up to a logarithmic factor. The explicit confidence contribution decreases as $t^{-1/2}$, while the gradient noise enters the leading term through $v$. The confidence-sequence guarantee also permits constant momentum weights, but the decay rate is established for the schedules in~\eqref{eq:rate-schedule}.

The same schedules give the following bound for the nuclear criterion.

\begin{corollary}[Worst-case decay for nuclear-norm stationarity]
\label{cor:nuclear-certificate-rate}
Under the conditions of Proposition~\ref{prop:confidence-sequence-rate}, there exists a universal constant $K > 0$ such that, for every $\alpha \in (0, 1)$ and every integer $t \geq t_0$,
\begin{equation}\label{eq:nuclear-certificate-rate}
\E[U_t^*(\alpha)]
\leq
K \left(\frac{r^2 L \Delta v^2}{t}\right)^{1/4} \left[1 + \log\left(1 + \frac{t}{t_0}\right)\right]
+ \sigma \sqrt{\frac{8 r \log(1/\alpha)}{t}}.
\end{equation}
\end{corollary}

Both bounds have the same leading dependence on $r$, $L$, $\Delta$, $v$, and $t$. For the nuclear criterion, this agrees, up to the logarithmic factor, with the leading stochastic term in~\cite[Corollary~4.2]{shen2025convergence}, which bounds the expected average nuclear norm of the gradient using parameters chosen for a fixed horizon. For ordinary momentum and exact polar updates, the horizon-free analysis in~\cite[Theorem~6 and Remark~7]{chang2025convergence} establishes an $\mathcal O((1 + \log t) t^{-1/4})$ bound for the expected average Frobenius norm of the gradient. Here, the same decay order is established for the observable upper confidence bounds.

The confidence sequences also yield bounds on the expected average gradient norm. We state and prove this consequence in Appendix~\ref{sec:expectation-convergence}.

\begin{remark}[Extension to bounded conditional variance]
\label{rem:finite-variance-rate}
Suppose the conditions of Proposition~\ref{prop:confidence-sequence-rate} hold with Assumption~\ref{assump:subgaussian-noise} replaced by Assumption~\ref{assump:finite-variance-noise}, and use the confidence sequences with initialization~\eqref{eq:finite-variance-initialization}. Under these assumptions, the bounds in~\eqref{eq:frobenius-certificate-rate} and~\eqref{eq:nuclear-certificate-rate} remain valid with their explicit confidence contributions replaced, respectively, by
\[
4 \sigma \sqrt{\frac{\alpha^{-1} - 1}{t}} \qquad \text{and} \qquad 4 \sigma \sqrt{\frac{r (\alpha^{-1} - 1)}{t}}.
\]
The expected momentum and descent estimates require only conditional unbiasedness and~\eqref{eq:total-conditional-variance}. The change in initialization therefore affects only the explicit confidence contributions, and both bounds retain the same decay order for a fixed confidence level. Assumption~\ref{assump:finite-variance-noise} also permits the choice $v^2 = p q \sigma^2$, although a smaller valid bound may be used. \hfill $\clubsuit$
\end{remark}

%--------------------------------------------------------------------------------

\subsection{Trajectory adaptivity}
\label{subsec:trajectory-adaptivity}

Subsection~\ref{subsec:worst-case-decay} establishes a worst-case rate of order $t^{-1/4}$ up to a logarithmic factor for the expected size of the upper confidence bounds. We now show how favorable trajectories can lead to faster certification and explain the respective roles of $C_t(\alpha)$ and $B_t(\alpha)$.

As a first illustration, suppose that $G_s = 0$ for $s = 1, \ldots, t$. Since $M_0 = 0$, the Muon recursion gives $M_s = D_s = 0$ throughout this history. Every increment in~\eqref{eq:observable-recursion} vanishes, and $B_0(\alpha) \leq C_0(\alpha)$ gives
\begin{equation}\label{eq:zero-gradient-certificate}
U_t(\alpha) = \sqrt{\frac{B_0(\alpha)}{t}}.
\end{equation}
This $t^{-1/2}$ decay holds for every parameter sequence allowed by Assumption~\ref{assump:predictability}. Zero observed stochastic gradients do not, by themselves, imply that the true gradient at $W_1$ is zero.

The next result extends this observation to nonzero stochastic gradients and updates. It controls the entire upper confidence bound through the cumulative squared norms of the observed stochastic gradients.

\begin{proposition}[Trajectory-dependent decay]
\label{prop:trajectory-adaptive-decay}
For ideal Muon with the parameters in~\eqref{eq:rate-time-offset}--\eqref{eq:rate-schedule}, the sub-Gaussian upper confidence bound satisfies, on every trajectory and for every $\alpha \in (0, 1)$,
\begin{equation}\label{eq:trajectory-adaptive-decay}
\frac{S_t}{t} + \sqrt{\frac{[B_t(\alpha)]_+}{t}}
\leq
\sqrt{\frac{6}{t}\left(L \Delta + \sigma^2 \log(1/\alpha) + \sum_{s=1}^t \|G_s\|_F^2\right)}, \qquad t \geq 1.
\end{equation}
In particular, if $\sum_{s=1}^{\infty} \|G_s\|_F^2 < \infty$, then $U_t(\alpha) = \mathcal O(t^{-1/2})$ for fixed problem parameters and confidence level $1 - \alpha$.
\end{proposition}

Proposition~\ref{prop:trajectory-adaptive-decay} bounds the size of the computed certificate on every trajectory, including those outside the event of simultaneous coverage. More generally, if $\sum_{s=1}^t \|G_s\|_F^2 = \mathcal O(\log(1 + t))$, then $U_t(\alpha) = \mathcal O(\sqrt{\log(1 + t)/t})$. When gradient noise persists, the cumulative squared gradient norms may instead grow linearly, so~\eqref{eq:trajectory-adaptive-decay} need not imply decay. The comparison below will show why $C_t(\alpha)$ remains useful in that case.

For ideal Muon, the squared update satisfies
\begin{equation}\label{eq:muon-update-length}
\|W_{s + 1} - W_s\|_F^2 = \eta_s^2 \rank(M_s).
\end{equation}
For a fixed stepsize, its value at full rank is independent of the magnitude of the momentum~\cite[Section~3.4.1]{lau2025polargrad}. The displacement contribution in $C_t(\alpha)$ can therefore remain significant even when the observed gradients become small. The following lemma quantifies its effect on the overall bound.

\begin{lemma}[Comparison with the bound based on $C_t(\alpha)$]
\label{lem:full-rank-certificate-comparison}
For ideal Muon with the parameters in~\eqref{eq:rate-time-offset}--\eqref{eq:rate-schedule}, consider a trajectory for which
\[
\sum_{s=1}^{\infty} \|G_s\|_F^2 < \infty, \qquad \rank(M_s) = r \quad \text{for every } s \geq 1.
\]
Then, for every fixed $\alpha \in (0, 1)$,
\begin{equation}\label{eq:full-rank-certificate-comparison}
\lim_{t \to \infty} t^{1/4}\left(\frac{S_t}{t} + \sqrt{\frac{[C_t(\alpha)]_+}{t}}\right)
=
2 \sqrt{2} (L \Delta v^2)^{1/4}.
\end{equation}
\end{lemma}

Together, Proposition~\ref{prop:trajectory-adaptive-decay} and Lemma~\ref{lem:full-rank-certificate-comparison} establish an improvement from order $t^{-1/4}$ to $\mathcal O(t^{-1/2})$ on the same trajectories. The bound based on $B_t(\alpha)$ allows this improvement because it does not contain the displacement term weighted by $a_t^{-2}$. The next example shows that these trajectories can arise with nonzero stochastic gradients and full-rank momentum at every iteration.

\begin{example}[Faster certification with full-rank momentum]
\label{ex:full-rank-faster-certification}
Take $p = q = r$, $W_1 = 0$, and consider the smooth convex loss
\[
f(W) \coloneqq \sum_{i=1}^r \log\big(1 + \exp(W_{ii})\big).
\]
This function has infimum zero, $f(W_1) = r \log 2$, and a $1/4$-Lipschitz gradient. Let $\{\zeta_t\}_{t \geq 1}$ be independent random variables taking the values $-1$ and $1$ with equal probabilities, and use the stochastic gradients
\[
G_t \coloneqq \left(1 + \frac{\zeta_t}{2}\right) \nabla f(W_t).
\]
These gradients are conditionally unbiased, and the noise has Frobenius norm at most $\sqrt r/2$. We may therefore take $L = 1/4$, $\Delta = r \log 2$, and $\sigma^2 = v^2 = r/4$.

For $h_t \coloneqq \sum_{s=1}^{t - 1} \eta_s$, the iterates and stochastic gradients satisfy
\[
W_t = -h_t I_r, \qquad G_t = \frac{1 + \zeta_t/2}{1 + \exp(h_t)} I_r.
\]
Every stochastic gradient is a positive multiple of the identity. The momentum recursion therefore gives a positive multiple of the identity as well, so $D_t = I_r$ and $\rank(M_t) = r$ at every iteration. The random scaling changes the momentum magnitude but leaves the polar direction unchanged. Under the chosen stepsizes, $h_t$ grows as $t^{1/4}$, and consequently $\sum_{t=1}^{\infty} \|G_t\|_F^2 < \infty$ on every realization. Proposition~\ref{prop:trajectory-adaptive-decay} gives $U_t(\alpha) = \mathcal O(t^{-1/2})$, while Lemma~\ref{lem:full-rank-certificate-comparison} gives order $t^{-1/4}$ for the bound based only on $C_t(\alpha)$. \hfill $\clubsuit$
\end{example}

Persistent gradient noise leads to a different comparison. Momentum averaging can reduce the squared momentum norms without making the individual stochastic gradients small. The next lemma shows that the bound based only on $B_t(\alpha)$ can then retain a positive limit, while the bound based only on $C_t(\alpha)$ converges to zero.

\begin{lemma}[Comparison with the bound based on $B_t(\alpha)$]
\label{lem:persistent-noise-certificate-comparison}
For ideal Muon with the parameters in~\eqref{eq:rate-time-offset}--\eqref{eq:rate-schedule}, consider a trajectory for which
\[
\frac{1}{t} \sum_{s=1}^t \|M_s\|_F^2 \to 0, \qquad \frac{1}{t} \sum_{s=1}^t \|G_s\|_F^2 \to \nu^2
\]
as $t \to \infty$, for some $\nu > 0$. Then, for every fixed $\alpha \in (0, 1)$,
\begin{equation}\label{eq:persistent-noise-certificate-comparison}
\lim_{t \to \infty}\left(\frac{S_t}{t} + \sqrt{\frac{[C_t(\alpha)]_+}{t}}\right) = 0, \qquad
\lim_{t \to \infty}\left(\frac{S_t}{t} + \sqrt{\frac{[B_t(\alpha)]_+}{t}}\right) = \sqrt{2} \nu.
\end{equation}
\end{lemma}

Under the conditions of Lemma~\ref{lem:persistent-noise-certificate-comparison}, the average squared discrepancy $t^{-1} \sum_{s=1}^t \|G_s - M_{s - 1}\|_F^2$ converges to $\nu^2$. Its weight in $B_t(\alpha)$ tends to two, whereas its weight $2 a_t$ in $C_t(\alpha)$ tends to zero. This difference produces the two limits. In particular, the combined upper bound $U_t(\alpha)$ converges to zero on these trajectories.

These conditions can arise even when the true gradient is identically zero. For example, take $p = q = 1$, $f \equiv 0$, $W_1 = 0$, and $G_t = v \zeta_t$, where the $\zeta_t$ are independent random variables taking the values $-1$ and $1$ with equal probabilities. The assumptions hold with $\sigma = v$ and any positive supplied bounds $L$ and $\Delta$. Under the prescribed momentum schedule, $t^{-1} \sum_{s=1}^t M_s^2 \to 0$ almost surely, while $t^{-1} \sum_{s=1}^t G_s^2 = v^2$ for every $t$. Thus, Lemma~\ref{lem:persistent-noise-certificate-comparison} applies almost surely with $\nu = v$.

Neither recursion gives the smaller bound in both regimes, while their minimum retains the favorable behavior of each.

\begin{remark}[Extension to bounded conditional variance]
\label{rem:finite-variance-adaptivity}
The same pathwise arguments apply to the confidence sequence under Assumption~\ref{assump:finite-variance-noise}. With the initialization in~\eqref{eq:finite-variance-initialization}, the bound in Proposition~\ref{prop:trajectory-adaptive-decay} becomes
\begin{equation}\label{eq:finite-variance-adaptive-decay}
U_t(\alpha)
\leq
\sqrt{\frac{6}{t}\left(L \Delta + 2 \sigma^2\left(\frac{1}{\alpha} - 1\right) + \sum_{s=1}^t \|G_s\|_F^2\right)}, \qquad t \geq 1.
\end{equation}
For fixed problem parameters and confidence level, the favorable-trajectory decay orders are unchanged. Lemmas~\ref{lem:full-rank-certificate-comparison} and~\ref{lem:persistent-noise-certificate-comparison} also retain their conclusions and limiting constants, since the change in initialization adds only constants to $C_t(\alpha)$ and $B_t(\alpha)$.

Under either noise assumption, the nuclear-norm upper bound satisfies $U_t^*(\alpha) \leq \sqrt r U_t(\alpha)$ on every trajectory and therefore inherits the same favorable-trajectory decay orders for fixed dimensions. \hfill $\clubsuit$
\end{remark}

%--------------------------------------------------------------------------------
%--------------------------------------------------------------------------------
%--------------------------------------------------------------------------------

\section{Numerical Experiments}
\label{sec:experiments}

We now study how closely the upper confidence bounds track the average gradient norm and when they certify a prescribed accuracy. We consider a stochastic matrix factorization problem for which we can compute the true gradient at each iterate. Since the gradient is only locally Lipschitz, we first give a local version of our construction in Section~\ref{sec:observable-local-confidence-sequence}. We describe the experimental setup in Section~\ref{sec:experimental-setup} and present the results in Section~\ref{sec:empirical-results}.

\subsection{Observable local confidence sequence}
\label{sec:observable-local-confidence-sequence}

In many practical applications, including the one considered below, the smoothness and sub-Gaussian noise assumptions may be difficult to verify globally. For sufficiently regular objectives and data distributions, however, one can often verify both assumptions on a compact set fixed in advance, with constants depending on the set. To construct observable confidence sequences in this setting, we present the following local version of Theorem~\ref{thm:observable-confidence-sequence}. Its proof is given in the appendix.

\begin{lemma}[Local observable confidence sequence]
\label{lem:local-confidence-sequence}
Let $K \subset \R^{p \times q}$ be a closed convex set and let $L_K, \sigma_K > 0$. Suppose that Assumption~\ref{assump:predictability} holds and that the following conditions are satisfied.
\begin{itemize}
    \item[(i)] \emph{Local smoothness:} $f$ is bounded below, with $f_\star \coloneqq \inf_{W \in \R^{p \times q}} f(W) > -\infty$, and
    \[
        \norm{\nabla f(W) - \nabla f(V)}_F \le L_K\,\norm{W - V}_F,
        \qquad \forall W, V \in K.
    \]
    \item[(ii)] \emph{Unbiasedness and local sub-Gaussian noise:} for every $t \ge 1$, $\E[G_t \mid \cF_{t - 1}] = \nabla f(W_t)$, and, for every $\lambda \in \R$ and every $\cF_{t - 1}$-measurable random matrix $V \in \R^{p \times q}$,
    \[
        \E\left[\exp\bigl(\lambda\,\inner{V}{G_t - \nabla f(W_t)}\bigr) \,\middle|\, \cF_{t - 1}\right]
        \le
        \exp\left(\frac{\lambda^2\,\sigma_K^2\,\norm{V}_F^2}{2}\right),
        \qquad \text{almost surely on } \{W_t \in K\} .
    \]
    \item[(iii)] \emph{Initialization:} $\Delta$ satisfies~\eqref{eq:initial-suboptimality}, and $W_1 \in K$ and $W_1 - \nabla f(W_1)/L_K \in K$ almost surely.
\end{itemize}
Let $\tau_K \coloneqq \inf\{t \ge 1 :\ W_{t + 1} \notin K\}$, with $\inf \varnothing \coloneqq \infty$, and let $\{U_t^{(K)}(\alpha)\}_{t \ge 1}$ be the process defined in~\eqref{eq:certificate-initialization}--\eqref{eq:observable-confidence-sequences}, with $(L, \sigma^2)$ replaced by $(L_K, \sigma_K^2)$. Then, for every $\alpha \in (0, 1)$, the process
\[
    \widetilde{U}_t^{(K)}(\alpha) \coloneqq
    \begin{cases}
        U_t^{(K)}(\alpha) & \text{if } t < \tau_K, \\
        +\infty & \text{otherwise},
    \end{cases}
\]
is $\cF_t$-measurable for every $t \ge 1$ and is an anytime-valid upper confidence sequence for the average gradient norm at level $1 - \alpha$, in the sense of Definition~\ref{def:upper-confidence-sequence}.
\end{lemma}

For $K = \R^{p \times q}$, we have $\tau_K = \infty$ and Lemma~\ref{lem:local-confidence-sequence} reduces to Theorem~\ref{thm:observable-confidence-sequence}.

By taking $K$ to be a closed ball of radius $R$, we can use this lemma to construct observable confidence sequences even when the smoothness and noise assumptions of Theorem~\ref{thm:observable-confidence-sequence} hold only locally.

\subsection{Matrix factorization problems}
\label{sec:experimental-setup}

Following \cite{ma2026preconditioning}, we consider symmetric matrix factorization as a case study for Muon. To evaluate our confidence sequences and stopping times, we adapt the deterministic problem studied there to a stochastic setting.

Let $\nu$ be a probability distribution on $\Rd$ with mean zero and covariance matrix $\Sigma := \mathbb{E}_{X \sim \nu}[XX^T]$. We consider the following matrix factorization problem:
\begin{align*}
    \min_{W \in \R^{d \times k}} f(W) := \frac1{4}\normof{WW^T - \Sigma}^2_{\mathrm{F}} .
\end{align*}
The gradient of $f$ is given by $\nabla f (W) = (W W^T - \Sigma) W$. At each iteration, we estimate $\Sigma$ by the empirical second moment of a batch of $b \in \mathbb{N}^\star$ samples. Substituting this estimate for $\Sigma$ in the expression for $\nabla f(W_t)$ gives the stochastic gradient
\begin{align*}
    G_t := \left( W_t W_t^T - \frac1{b} \sum_{i=1}^b x_{i,t} x_{i,t}^T \right) W_t,
\end{align*}
where the batch $(x_{1,t}, \dots, x_{b,t}) \sim \nu^{\otimes b}$ is independent of the current iterate $W_t$. For the conditional noise bounds below, it suffices to draw the batch at iteration $t$ independently of $\cF_{t - 1}$. We implement four algorithms: SGD with momentum (Example~\ref{ex:momentum-sgd}), ideal Muon (Example~\ref{ex:ideal-muon}), Muon with Newton--Schulz iterations (Example~\ref{ex:newton-schulz-muon}), and regularized steepest descent in the operator norm (Example~\ref{ex:regularized-steepest-descent}). 

\medskip
\noindent\textbf{Estimation of the parameters.}
Fix $R > 0$ and consider the closed operator-norm ball $B_R := \setof{W \in \R^{d \times k},~ \normof{W}_{\mathrm{op}} \le R}$. For the bounded samples considered below, the smoothness and conditional sub-Gaussian noise conditions in Assumptions~\ref{assump:smoothness} and~\ref{assump:subgaussian-noise} hold on $B_R$ with constants $L_R$ and $\sigma_R^2$, respectively. Let $\tau_R := \inf\setof{t \ge 1,~ W_{t+1} \notin B_R}$ denote the first iteration at which an update leaves the ball. For $\alpha \in (0,1)$, we construct the upper confidence sequence of Lemma~\ref{lem:local-confidence-sequence} by setting
\begin{align*}
    \widetilde{U}_t^{(R)}(\alpha) := U_t(\alpha; L_R, \sigma_R^2) \quad \text{if } t < \tau_R, \qquad \widetilde{U}_t^{(R)}(\alpha) := +\infty \quad \text{otherwise},
\end{align*}
where $U_t(\alpha; L_R, \sigma_R^2)$ denotes the sequence computed from the initialization~\eqref{eq:certificate-initialization} and recursion~\eqref{eq:observable-recursion} with $(L_R, \sigma_R^2)$ in place of $(L, \sigma^2)$. By Lemma~\ref{lem:local-confidence-sequence}, the confidence sequence $\widetilde{U}_t^{(R)}(\alpha)$ is valid at level $1 - \alpha$.

Let $\lambda_1 \ge \dots \ge \lambda_d \geq 0$ be the eigenvalues of $\Sigma$ and $B > 0$ satisfy $\normof{x}_2^2 \le B$ a.s. for $x \sim \nu$. We use
\begin{align*}
    L_R := 2R^2 + \max(R^2, \lambda_1), \qquad \sigma_R^2 := \frac{B^2 R^2}{b}, \qquad \Delta := f(W_1) - \frac14 \sum_{i > k} \lambda_i^2.
\end{align*}
The first bound follows from $\nabla^2 f(W)[H] = H W^T W + W H^T W + (W W^T - \Sigma) H$. The second follows from Hoeffding's lemma, since $|\langle V, x x^T W \rangle| \le \normof{x}_2^2\, \normof{W}_{\mathrm{op}} \normof{V}_{\mathrm{F}} \le B R \normof{V}_{\mathrm{F}}$ for $W \in B_R$. The third is exact, since $\min (f) = \frac14 \sum_{i > k} \lambda_i^2$ by the Eckart--Young theorem \cite{eckart1936approximation}.

\begin{remark}
In our experiments, we use knowledge of $\Sigma$ and $B$ to compute $L_R$, $\sigma_R^2$, and $\Delta$. The choice of $R$ involves a trade-off. A larger ball can contain a longer portion of a given trajectory, but both $L_R$ and $\sigma_R^2$ increase with $R$. In Section~\ref{sec:empirical-results}, we study how the choice of $R$ and the overestimation of the problem parameters affect the confidence bounds.
\end{remark}

\begin{figure}[t]
    \centering
    \includegraphics[width=\textwidth]{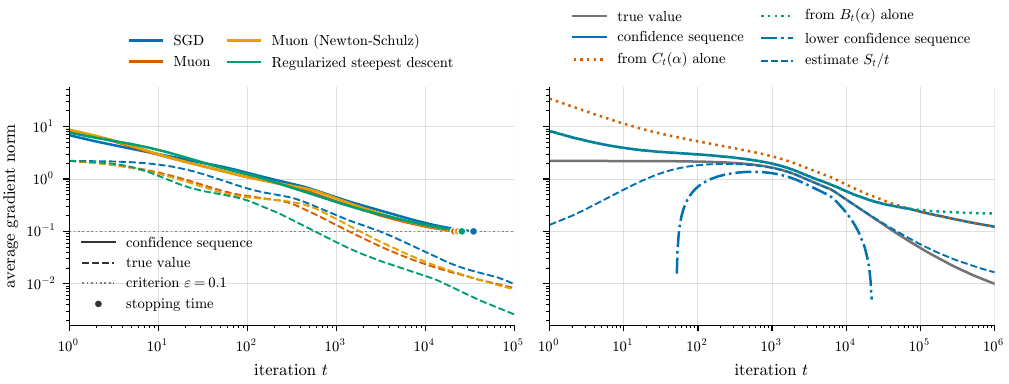}
    \caption{Left: confidence sequences $\widetilde{U}_t^{(R)}(\alpha)$ (solid) and average gradient norms~\eqref{eq:average-stationarity} (dashed) of the four algorithms, with $b = 512$, $T = 10^5$, $a_t = 0.1\,((1 + \tau)/(t + \tau))^{1/2}$ with $\tau=8.76$ (chosen so that $a_t$ satisfies the momentum condition in Theorem~\ref{thm:observable-confidence-sequence}), $\eta_t = 0.1\,(1 + t)^{-3/4}$ for both versions of Muon and $\eta_t = 0.1\,(1 + t)^{-1/2}$ for SGD and regularized steepest descent. Right: confidence sequence $\widetilde{U}_t^{(R)}(\alpha)$ of ideal Muon, upper bounds obtained from $C_t(\alpha)$ and $B_t(\alpha)$ alone, lower confidence sequence~\eqref{eq:observable-lower-confidence-sequence}, and estimate $S_t/t$, with $b = 64$, $T = 10^6$, and the schedules suggested by Equation~\eqref{eq:rate-schedule}.}
    \label{fig:confidence-algo-comparison}
\end{figure}

\begin{figure}[t]
    \centering
    \includegraphics[width=\textwidth]{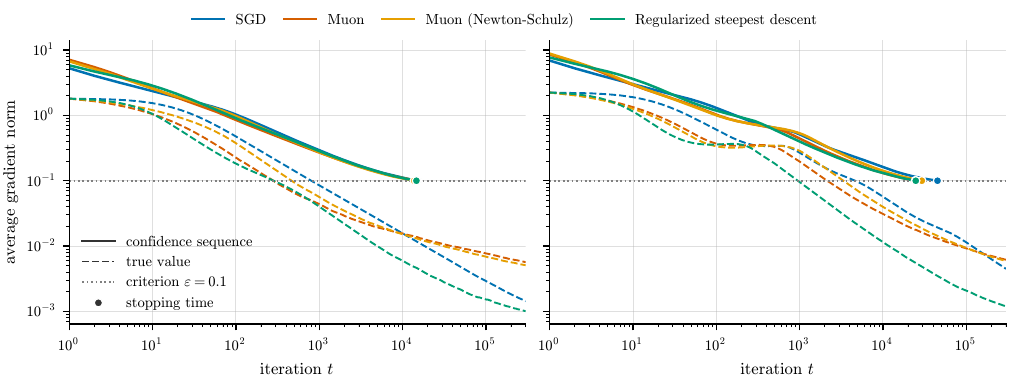}
    \caption{Same setting as the left panel of Figure~\ref{fig:confidence-algo-comparison}, with ambient dimension $d = 5$ (left) and $d = 1000$ (right) instead of $d = 100$, and $T = 3 \cdot 10^5$ iterations. We keep the other experimental settings fixed.}
    \label{fig:confidence-dimension}
\end{figure}

\medskip
\noindent\textbf{Data and hyperparameters.}
We take $d = 100$, $r = k = 5$, and $\Sigma = V \operatorname{diag}(\lambda_1, \dots, \lambda_r)\, V^T$, where $V \in \R^{d \times r}$ has orthonormal columns drawn uniformly at random, and the eigenvalues $\lambda_i = \kappa^{-(i - 1)/(r - 1)}$ decrease geometrically from $\lambda_1 = 1$ to $\lambda_r = 1/\kappa$ with $\kappa = \lambda_1/\lambda_r = 125$. The data distribution $\nu$ is the law of $x = V \operatorname{diag}(\sqrt{3\lambda_1}, \dots, \sqrt{3\lambda_r})\, u$, where $u$ is uniform on $[-1, 1]^r$. Since the coordinates of $u$ have variance $1/3$, we have $\E[x x^T] = \Sigma$, and we use $B = 3 \operatorname{tr}(\Sigma) \approx 4.27$.
The algorithms are initialized using $W_1 := \alpha_{\mathrm{init}} O$, where $O \in \R^{d \times k}$ is the orthonormal factor of the QR decomposition of a matrix $Z$ whose coefficients are i.i.d. standard Gaussian, and $\alpha_{\mathrm{init}}>0$ is a hyperparameter. Unless mentioned otherwise, we use $\alpha_{\mathrm{init}}=1$. The scaled orthonormal initialization follows~\cite{ma2026preconditioning}. For a fair comparison, we use the same initial matrix for all four algorithms.
For $\alpha_{\mathrm{init}} = 1$ and $R \geq 1$, both points in condition (iii) of the local lemma belong to $B_R$. Indeed, $W_1^T W_1 = I_k$ and $0 \preceq \Sigma \preceq I_d$ imply that
\[
\normof{W_1 - \nabla f(W_1)/L_R}_{\mathrm{op}}
= \normof{\bigl((1 - 1/L_R) I_d + \Sigma/L_R\bigr)W_1}_{\mathrm{op}}
\leq 1.
\]
To approximate the polar factor in Muon, we perform $K = 5$ Newton--Schulz iterations~\cite{bernstein2024old} starting from $M_t / (\normof{M_t}_{\mathrm{F}} + 10^{-7})$ and using the coefficients $(3.4445, -4.7750, 2.0315)$. 
Unless stated otherwise, we take $R = 2$ and $b = 512$ and run each algorithm for $T = 10^5$ iterations. These choices give $L_R = 12$ and $\sigma_R^2 \approx 0.142$. For the initial matrix used in the baseline experiment, $\Delta \approx 1.48$.
Once $R$ and the tuning parameter $v$ are fixed, we can compute the stepsizes and momentum weights of Proposition~\ref{prop:confidence-sequence-rate} explicitly from Equation~\ref{eq:rate-schedule} with $L = L_R$.

\subsection{Empirical results}
\label{sec:empirical-results}

\medskip
\noindent\textbf{Visualization of the confidence sequences.} In Figure~\ref{fig:confidence-algo-comparison} (left), we plot the upper confidence sequence of Lemma~\ref{lem:local-confidence-sequence} together with the true average gradient norm for each of the four algorithms. We use stepsize and momentum schedules similar to those we expect to be optimal (see the caption for details). We observe that ideal Muon, Muon with Newton--Schulz iterations, and regularized steepest descent attain smaller average gradient norms than SGD with momentum. For $\varepsilon = 0.1$, all three methods also stop earlier than SGD with momentum. For all four algorithms, the upper confidence bounds track the variations in the true average gradient norms and are about an order of magnitude larger than the corresponding averages at the respective stopping times.

\begin{figure}[t]
    \centering
    \includegraphics[width=\textwidth]{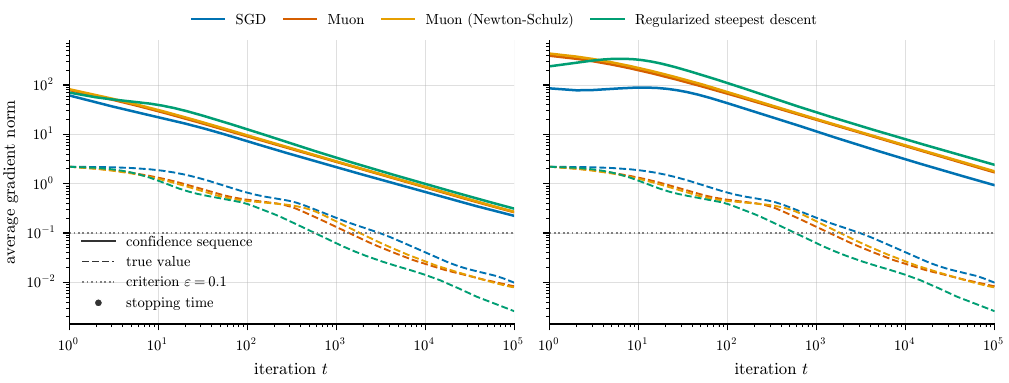}
    \caption{Same setting as the left panel of Figure~\ref{fig:confidence-algo-comparison}. Left: $L_R$, $\sigma_R^2$, and $\Delta$ multiplied by $10$. Right: $R = 20$ instead of $R = 2$, which gives $L_R = 1200$ and $\sigma_R^2 \approx 14.2$.}
    \label{fig:confidence-misspecification}
\end{figure}

In Figure~\ref{fig:confidence-algo-comparison} (right), we focus on ideal Muon and use the stepsizes and momentum weights of Proposition~\ref{prop:confidence-sequence-rate}. In addition to the upper confidence sequence, we plot the lower confidence sequence in~\eqref{eq:observable-lower-confidence-sequence}, adapted to the local setting as in Lemma~\ref{lem:local-confidence-sequence}, as well as the quantities $S_t/t$, $S_t/t + \sqrt{[C_t(\alpha)]_+/t}$, and $S_t/t + \sqrt{[B_t(\alpha)]_+/t}$ appearing in the construction of the upper confidence sequence in~\eqref{eq:observable-confidence-sequences}. With these schedules, the true average gradient norm decreases very slowly over the first $10^3$ iterations and more rapidly thereafter. The upper confidence bound follows a similar pattern, although its rate of decay becomes apparent only after about $10^4$ iterations. The lower confidence bound is zero for most of the run and takes positive values around the time when the true average gradient norm starts to decrease more rapidly. Interestingly, $S_t/t$ is quite close to the true average gradient norm and appears to decrease at a similar rate, while the square-root term in the upper confidence bound appears to be more conservative. The upper bound based on $B_t(\alpha)$ is initially smaller than the one based on $C_t(\alpha)$ but eventually levels off. We attribute this plateau to the sensitivity of the bound based on $B_t(\alpha)$ to persistent gradient noise, in agreement with Lemma~\ref{lem:persistent-noise-certificate-comparison}. By iteration $10^5$, the bound based on $C_t(\alpha)$ has become the smaller of the two. It appears less sensitive to persistent gradient noise and determines the subsequent decay of the upper confidence bound.

\begin{figure}[t]
    \centering
    \includegraphics[width=\textwidth]{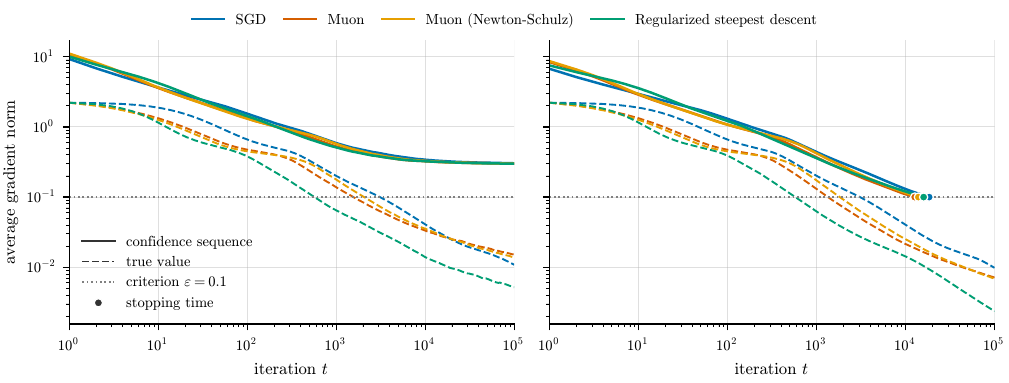}
    \caption{Same setting as the left panel of Figure~\ref{fig:confidence-algo-comparison}, with batch size $b = 32$ (left) and $b = 1024$ (right) instead of $b = 512$.}
    \label{fig:confidence-bc-R}
\end{figure}

\medskip
\noindent\textbf{Adaptivity to problem instances.} In Figure~\ref{fig:confidence-dimension}, we consider the same setting as in Figure~\ref{fig:confidence-algo-comparison} (left), but vary the ambient dimension $d$. We take $d = 5$ in the left panel and $d = 1000$ in the right panel. We observe that the qualitative behavior of the confidence sequences is similar across the three values of $d$, illustrating the adaptivity of our framework to different problem instances.

\medskip
\noindent\textbf{Misspecification of the parameters.} The construction of the confidence sequences in Figure~\ref{fig:confidence-algo-comparison} uses oracle knowledge of $\Sigma$ to compute $L_R$, $\sigma_R^2$, and $\Delta$, as described in Section~\ref{sec:experimental-setup}. To study the effect of overestimating these quantities, we use the same setting in Figure~\ref{fig:confidence-misspecification} (left) as in Figure~\ref{fig:confidence-algo-comparison} (left), but take $L_R' = 10 L_R$, $(\sigma_R')^2 = 10 \sigma_R^2$, and $\Delta' = 10 \Delta$. The resulting confidence sequences still track the main variations in the true average gradient norms but are about an order of magnitude larger. A similar sensitivity to parameter misspecification is observed in~\cite{aolaritei2026beyond} for the Hoeffding-based confidence sequences for strongly convex SGD (without momentum).

Our choice of $R$ also relies on oracle knowledge of $\Sigma$. To make it unlikely that the iterates leave the ball, we choose $R = 2$ to exceed both the operator norm of the initial iterate and $\sqrt{\|\Sigma\|_{\mathrm{op}}}$. In Figure~\ref{fig:confidence-misspecification} (right), we recompute the confidence sequences along the same trajectories as in Figure~\ref{fig:confidence-algo-comparison} (left), this time with $R' = 10R = 20$. We observe that the upper confidence bounds are highly sensitive to the choice of $R$ and become substantially larger for $R' = 20$.

\medskip
\noindent\textbf{Effect of the batch size.} In Figure~\ref{fig:confidence-bc-R}, we consider the same setting as in Figure~\ref{fig:confidence-algo-comparison} (left), but with batch sizes $b = 32$ (left) and $b = 1024$ (right). With the smaller batch size, the upper confidence bounds level off for all four algorithms. We attribute this behavior to persistent gradient noise. With the larger batch size, the confidence sequences appear to be much less affected by persistent noise, and all four algorithms reach the stopping criterion much sooner.

\section*{Acknowledgements}

L.A. acknowledges support from the European Union (ERC-2022-SYG-OCEAN-101071601). Views and opinions expressed are however those of the author only and do not necessarily reflect those of the European Union or the European Research Council Executive Agency. Neither the European Union nor the granting authority can be held responsible for them. B.D. and P.R. were supported by UK Research and Innovation (UKRI) under the UK government’s Horizon Europe funding guarantee [grant number EP/Y028333/1].
This work has benefited from public funding from the IA-Cluster PR[AI]RIE-PSAI project, managed by the French National
Research Agency (ANR) as part of the France 2030 program.

\section*{AI Use Statement}

We used ChatGPT to develop parts of the proofs (particularly the convergence rate analysis) and refine the writing of the manuscript. We used Claude to develop the code for the numerical experiments. The authors carefully checked all proofs, code, and experimental results and take full responsibility for the content of this paper.

\bibliographystyle{abbrvnat}
\bibliography{bibfile.bib}

%--------------------------------------------------------------------------------
%--------------------------------------------------------------------------------
%--------------------------------------------------------------------------------

\appendix

\section{Proofs}
\label{sec:proofs}

In this section, we present the omitted proofs of all our main results.

\subsection{Proofs for Section~\ref{sec:confidence-sequence}}

\subsubsection{Proof of Theorem~\ref{thm:observable-confidence-sequence}}

Fix $\alpha \in (0, 1)$. In what follows, we will show that, on a single event of probability at least $1 - \alpha$, for every $t \geq 1$,
\begin{equation}\label{eq:joint-energy-bound}
2 L \big(f(W_{t + 1}) - f_\star\big)
+ \sum_{s=1}^t \|\nabla f(W_s) - M_s + L \eta_s D_s\|_F^2
\leq
\min\{C_t(\alpha), B_t(\alpha)\}.
\end{equation}
On this event, $\min\{C_t(\alpha), B_t(\alpha)\} \geq 0$, so
\[
\min\{C_t(\alpha), B_t(\alpha)\} = [\min\{C_t(\alpha), B_t(\alpha)\}]_+.
\]
This matches the theorem's statement and will be enough to conclude. Indeed, by definition of $f_\star$, the above leads to
\[
\sum_{s=1}^t \|\nabla f(W_s) - M_s + L \eta_s D_s\|_F^2 \leq \min\{C_t(\alpha), B_t(\alpha)\}.
\]
By Jensen's inequality, we therefore obtain that
\[
\sqrt{\sum_{s=1}^t \|\nabla f(W_s) - M_s + L \eta_s D_s\|_F^2}
\geq
\frac{1}{\sqrt{t}} \sum_{s=1}^t \|\nabla f(W_s) - M_s + L \eta_s D_s\|_F.
\]
Then, by the reverse triangle inequality,
\[
\sqrt{\sum_{s=1}^t \|\nabla f(W_s) - M_s + L \eta_s D_s\|_F^2}
\geq
\frac{1}{\sqrt{t}} \sum_{s=1}^t \big(\|\nabla f(W_s)\|_F - \|M_s - L \eta_s D_s\|_F\big).
\]
Rearranging the terms, dividing both sides by $\sqrt{t}$, and using~\eqref{eq:joint-energy-bound}, we obtain, on the same event,
\[
\frac{1}{t} \sum_{s=1}^t \|\nabla f(W_s)\|_F
\leq
\frac{1}{t} \sum_{s=1}^t \|M_s - L \eta_s D_s\|_F
+ \frac{1}{\sqrt{t}} \sqrt{\min\{C_t(\alpha), B_t(\alpha)\}}
=
U_t(\alpha),
\]
which gives the claimed upper bound on this event. Interchanging the two norms in the reverse triangle inequality also gives the opposite bound, so on the same event,
\begin{equation}\label{eq:frobenius-confidence-sequence}
\left|\frac{1}{t} \sum_{s=1}^t \|\nabla f(W_s)\|_F
- \frac{S_t}{t}\right|
\leq
\sqrt{\frac{\min\{C_t(\alpha), B_t(\alpha)\}}{t}}, \qquad t \geq 1,
\end{equation}
which additionally yields the lower confidence sequence of Remark~\ref{rem:lower-confidence-bound}.
Now we have to prove~\eqref{eq:joint-energy-bound}.

\medskip
\noindent\textbf{Reduction to the momentum approximation error.} For the proof only, define:
\[
e_s \coloneqq M_s - \nabla f(W_s), \qquad s \geq 1 .
\]
By Assumption~\ref{assump:smoothness}, we have that
\[
f(V)
\leq
f(W) + \langle \nabla f(W), V - W \rangle
+ \frac{L}{2} \|V - W\|_F^2, \qquad \forall~ W, V \in \R^{p \times q}.
\]
Applying this inequality with $W = W_s$ and $V = W_{s + 1} = W_s - \eta_s D_s$, and multiplying by $2 L$, we obtain
\[
2 L f(W_{s + 1}) \leq 2 L f(W_s) - 2 L \eta_s \langle \nabla f(W_s), D_s \rangle + L^2 \eta_s^2 \|D_s\|_F^2.
\]
Adding the identity
\[
\|\nabla f(W_s) - M_s + L \eta_s D_s\|_F^2
=
\|e_s\|_F^2 - 2 L \eta_s \langle e_s, D_s \rangle
+ L^2 \eta_s^2 \|D_s\|_F^2
\]
and using $\nabla f(W_s) + e_s = M_s$ gives
\begin{align*}
&2 L \big(f(W_{s + 1}) - f_\star\big) + \|\nabla f(W_s) - M_s + L \eta_s D_s\|_F^2 \\
&\leq 2 L \big(f(W_s) - f_\star\big) + \|e_s\|_F^2
- 2 L \eta_s \langle \nabla f(W_s) + e_s, D_s \rangle
+ 2 L^2 \eta_s^2 \|D_s\|_F^2 \\
&= 2 L \big(f(W_s) - f_\star\big) + \|e_s\|_F^2
- 2 L \eta_s \langle M_s, D_s \rangle
+ 2 L^2 \eta_s^2 \|D_s\|_F^2.
\end{align*}

Moving $2 L(f(W_s) - f_\star)$ to the left-hand side produces a telescoping sum. Summing over $s$ and using~\eqref{eq:initial-suboptimality} gives
\begin{multline}\label{eq:descent-reduction}
2 L \big(f(W_{t + 1}) - f_\star\big) + \sum_{s=1}^t \|\nabla f(W_s) - M_s + L \eta_s D_s\|_F^2 \\
\leq
2 L \Delta + \sum_{s=1}^t \|e_s\|_F^2
- 2 L \sum_{s=1}^t \eta_s \langle M_s, D_s \rangle
+ 2 L^2 \sum_{s=1}^t \eta_s^2 \|D_s\|_F^2.
\end{multline}

The only thing left to control is $\sum_{s=1}^t \|e_s\|_F^2$. We will upper bound it to obtain both $B_t(\alpha)$ and $C_t(\alpha)$ in~\eqref{eq:descent-reduction}.

\medskip
\noindent\textbf{Bounding by $C_t(\alpha)$.}

Define the error before updating the momentum
\[
v_s \coloneqq M_{s - 1} - \nabla f(W_s), \qquad s \geq 1.
\]
The matrix $v_s$ is $\cF_{s - 1}$-measurable. By the momentum recursion, $e_t = v_t + a_t (G_t - M_{t - 1})$, and therefore
% \[
% e_t = v_t + a_t (G_t - M_{t - 1}),
% \]
% and therefore
\begin{align}
\label{eq:momentum-error-identity}
\frac{\|e_t\|_F^2}{a_t} &= \frac{\|v_t\|_F^2}{a_t} + 2 \langle v_t, G_t - M_{t - 1} \rangle
+ a_t \|G_t - M_{t - 1}\|_F^2 \notag \\
&= \left(\frac{1}{a_t} - 2\right) \|v_t\|_F^2
+ a_t \|G_t - M_{t - 1}\|_F^2 + 2 \langle v_t, G_t - \nabla f(W_t) \rangle.
\end{align}
The last equality uses $G_t - M_{t - 1} = G_t - \nabla f(W_t) - v_t$.

We will bound the last term in~\eqref{eq:momentum-error-identity} with high probability. Define the nonnegative adapted process
\[
\mathcal L_t
\coloneqq
\exp\left\{ \frac{1}{4 \sigma^2} \sum_{s=1}^t \left( 2 \langle v_s, G_s - \nabla f(W_s) \rangle - \frac{1}{2} \|v_s\|_F^2 \right) \right\}, \qquad \mathcal L_0 \coloneqq 1.
\]
Since $v_t$ is $\mathcal{F}_{t-1}$-measurable, Assumption~\ref{assump:subgaussian-noise}, applied with $V = v_t$ and $\lambda = 1/(2 \sigma^2)$, gives
\begin{align*}
\E[\mathcal L_t \mid \cF_{t - 1}] &= \mathcal L_{t - 1} \exp\left(-\frac{\|v_t\|_F^2}{8 \sigma^2}\right) \E\left[ \exp\left( \frac{\langle v_t, G_t - \nabla f(W_t) \rangle}{2 \sigma^2} \right) \middle| \cF_{t - 1} \right] \\
&\leq \mathcal L_{t - 1} \exp\left(-\frac{\|v_t\|_F^2}{8 \sigma^2}\right) \exp\left(\frac{\|v_t\|_F^2}{8 \sigma^2}\right)
=
\mathcal L_{t - 1}.
\end{align*}
Here the $\cF_{t - 1}$-measurability of $\mathcal L_{t - 1}$ and $\|v_t\|_F^2$ has been used. Taking expectations gives $\E[\mathcal L_t] \leq \E[\mathcal L_{t - 1}] \leq \cdots \leq 1$, so the process is integrable. Thus, $\{\mathcal L_t\}_{t \geq 0}$ is a nonnegative supermartingale starting from $1$. For any $\alpha \in (0,1)$, Ville's inequality~\cite{ville1939,howard2020time} gives
\[
\Prob\left(\exists t \geq 0, ~ \mathcal L_t \geq \frac{1}{\alpha}\right) \leq \alpha.
\]
Taking the complementary event, applying $\log$ on both sides and multiplying by $4 \sigma^2$ implies that
\begin{equation}\label{eq:noise-event}
\mathcal E_\alpha
\coloneqq
\left\{ \forall t \geq 1:\ 2 \sum_{s=1}^t \langle v_s, G_s - \nabla f(W_s) \rangle
\leq
\frac{1}{2} \sum_{s=1}^t \|v_s\|_F^2
+ 4 \sigma^2 \log(1/\alpha) \right\}
\end{equation}
has probability at least $1 - \alpha$.

On $\mathcal E_\alpha$, fix any $t \geq 1$. Summing~\eqref{eq:momentum-error-identity} and using~\eqref{eq:noise-event} gives
\begin{equation}\label{eq:momentum-error-before-drift}
\sum_{s=1}^t \frac{\|e_s\|_F^2}{a_s}
\leq
\sum_{s=1}^t \left(\frac{1}{a_s} - \frac{3}{2}\right) \|v_s\|_F^2
+ \sum_{s=1}^t a_s \|G_s - M_{s - 1}\|_F^2
+ 4 \sigma^2 \log(1/\alpha).
\end{equation}

We finally need to control the sum involving $\|v_s\|_F^2$. Set $e_0 \coloneqq - \nabla f(W_1)$ and observe that
\[
v_s = e_{s - 1} + \nabla f(W_{s - 1}) - \nabla f(W_s),
\]
including $s = 1$ under the convention $W_0 = W_1$. For any $a \in (0, 1/2]$ and matrices $e, u$, Young's inequality gives that
\begin{equation}\label{eq:young-momentum}
\left(\frac{1}{a} - \frac{3}{2}\right) \|e + u\|_F^2
\leq
\left(\frac{1}{a} - 1\right) \|e\|_F^2
+ \frac{2}{a^2} \|u\|_F^2.
\end{equation}
Indeed, writing $b = 1/a - 3/2 \geq 0$, we have
\[
2 b \langle e, u \rangle \leq \frac{1}{2} \|e\|_F^2 + 2 b^2 \|u\|_F^2,
\]
and hence
\[
b \|e + u\|_F^2
=
b \|e\|_F^2 + 2 b \langle e, u \rangle
+ b \|u\|_F^2
\leq
\left(b + \frac{1}{2}\right) \|e\|_F^2
+ (b + 2 b^2) \|u\|_F^2.
\]
Since $b + 1/2 = 1/a - 1$ and $b + 2 b^2 = 2(1/a - 3/2)(1/a - 1) \leq 2/a^2$, this proves~\eqref{eq:young-momentum}. Applying it to $v_s = e_{s - 1} + \nabla f(W_{s - 1}) - \nabla f(W_s)$ and using smoothness gives
\begin{align*}
\left(\frac{1}{a_s} - \frac{3}{2}\right) \|v_s\|_F^2 &\leq \left(\frac{1}{a_s} - 1\right) \|e_{s - 1}\|_F^2
+ \frac{2}{a_s^2} \|\nabla f(W_{s - 1}) - \nabla f(W_s)\|_F^2 \\
&\leq \left(\frac{1}{a_s} - 1\right) \|e_{s - 1}\|_F^2 + \frac{2 L^2}{a_s^2} \|W_s - W_{s - 1}\|_F^2.
\end{align*}
Substituting into~\eqref{eq:momentum-error-before-drift} gives
\[
\sum_{s=1}^t \frac{\|e_s\|_F^2}{a_s}
\leq
\sum_{s=1}^t \left(\frac{1}{a_s} - 1\right) \|e_{s - 1}\|_F^2
+ \sum_{s=1}^t a_s \|G_s - M_{s - 1}\|_F^2
+ 2 L^2 \sum_{s=1}^t \frac{\|W_s - W_{s - 1}\|_F^2}{a_s^2}
+ 4 \sigma^2 \log(1/\alpha).
\]
In the first sum on the right, shifting the index gives
\[
\sum_{s=1}^t \left(\frac{1}{a_s} - 1\right) \|e_{s - 1}\|_F^2
=
\left(\frac{1}{a_1} - 1\right) \|e_0\|_F^2
+ \sum_{s=1}^{t - 1} \left(\frac{1}{a_{s + 1}} - 1\right) \|e_s\|_F^2.
\]
Moving the sum over $s = 1, \ldots, t - 1$ to the left-hand side, we get
\begin{multline*}
\sum_{s=1}^{t - 1} \left(\frac{1}{a_s} - \frac{1}{a_{s + 1}} + 1\right) \|e_s\|_F^2 + \frac{\|e_t\|_F^2}{a_t} \\
\leq
\left(\frac{1}{a_1} - 1\right) \|e_0\|_F^2
+ \sum_{s=1}^t a_s \|G_s - M_{s - 1}\|_F^2
+ 2 L^2 \sum_{s=1}^t \frac{\|W_s - W_{s - 1}\|_F^2}{a_s^2}
+ 4 \sigma^2 \log(1/\alpha).
\end{multline*}
Assumption~\ref{assump:predictability} ensures that
\[
\frac{1}{a_s} - \frac{1}{a_{s + 1}} + 1
=
1 - \left(\frac{1}{a_{s + 1}} - \frac{1}{a_s}\right)
\geq
\frac{1}{2}, \qquad \frac{1}{a_t} \geq 2.
\]
Thus, the left-hand side is at least $\frac{1}{2} \sum_{s=1}^t \|e_s\|_F^2$, also when $t = 1$ and the first sum is empty.

The only unobservable quantity remaining on the right is $\|e_0\|_F^2$. By smoothness and the definition of $f_\star$,
\[
f_\star \leq f\left(W_1 - \frac{1}{L} \nabla f(W_1)\right) \leq f(W_1) - \frac{1}{2 L} \|\nabla f(W_1)\|_F^2.
\]
Therefore, by~\eqref{eq:initial-suboptimality},
\[
\|e_0\|_F^2 = \|\nabla f(W_1)\|_F^2 \leq 2 L \big(f(W_1) - f_\star\big) \leq 2 L \Delta.
\]
Substituting this bound and multiplying by two gives
\begin{multline}\label{eq:cumulative-momentum-error}
\sum_{s=1}^t \|M_s - \nabla f(W_s)\|_F^2
\leq
4 L \Delta \left(\frac{1}{a_1} - 1\right)
+ 8 \sigma^2 \log(1/\alpha) \\
+ 2 \sum_{s=1}^t a_s \|G_s - M_{s - 1}\|_F^2 + 4 L^2 \sum_{s=1}^t \frac{\|W_s - W_{s - 1}\|_F^2}{a_s^2}.
\end{multline}

Substituting~\eqref{eq:cumulative-momentum-error} into~\eqref{eq:descent-reduction} gives the bound by $C_t(\alpha)$. Indeed, the initial terms are
\[
2 L \Delta + 4 L \Delta \left(\frac{1}{a_1} - 1\right)
+ 8 \sigma^2 \log(1/\alpha)
=
\left(\frac{4}{a_1} - 2\right) L \Delta
+ 8 \sigma^2 \log(1/\alpha)
=
C_0(\alpha),
\]
and the remaining terms are the increments defining $C_t(\alpha)$ in~\eqref{eq:observable-recursion}.

\medskip
\noindent\textbf{Bounding by $B_t(\alpha)$.} For this bound, we use~\eqref{eq:noise-event} directly. Since $e_s = v_s + a_s (G_s - M_{s - 1})$ and $G_s - \nabla f(W_s) = v_s + G_s - M_{s - 1}$, expanding and completing the square gives
\begin{align*}
\|e_s\|_F^2 & = \|v_s\|_F^2 + 2 a_s \langle v_s, G_s - M_{s - 1} \rangle + a_s^2 \|G_s - M_{s - 1}\|_F^2 \\
&= 2 \langle v_s, G_s - \nabla f(W_s) \rangle
- \frac{1}{2} \|v_s\|_F^2 + \big[a_s^2 + 2(1 - a_s)^2\big] \|G_s - M_{s - 1}\|_F^2 \\
&{}- \frac{1}{2} \|v_s + 2(1 - a_s) (G_s - M_{s - 1})\|_F^2.
\end{align*}
Discarding the last term, summing over $s = 1, \ldots, t$, and applying~\eqref{eq:noise-event}, we obtain
\begin{equation}\label{eq:cumulative-momentum-error-direct}
\sum_{s=1}^t \|M_s - \nabla f(W_s)\|_F^2
\leq
\sum_{s=1}^t \big[a_s^2 + 2(1 - a_s)^2\big] \|G_s - M_{s - 1}\|_F^2
+ 4 \sigma^2 \log(1/\alpha).
\end{equation}
Substituting into~\eqref{eq:descent-reduction} now gives the bound by $B_t(\alpha)$, since $2 L \Delta + 4 \sigma^2 \log(1/\alpha) = B_0(\alpha)$ and the remaining terms are its increments in~\eqref{eq:observable-recursion}. Both bounds hold on $\mathcal E_\alpha$, so taking their minimum proves~\eqref{eq:joint-energy-bound} for every $t \geq 1$ on this event. Since $\Prob(\mathcal E_\alpha) \geq 1 - \alpha$, this concludes the proof.

%--------------------------------------------------------------------------------

\subsubsection{Proof of Corollary~\ref{cor:nuclear-confidence-sequence}}

Fix $\alpha \in (0, 1)$. Consider the event $\mathcal E_\alpha$ constructed in the proof of Theorem~\ref{thm:observable-confidence-sequence}. On this event,~\eqref{eq:joint-energy-bound} and the definition of $f_\star$ give
\[
\sum_{s=1}^t
\|\nabla f(W_s) - M_s + L \eta_s D_s\|_F^2
\leq
\min\{C_t(\alpha), B_t(\alpha)\},
\quad t \geq 1.
\]
By the triangle inequality and the comparison $\|A\|_* \leq \sqrt r \|A\|_F$,
\[
\frac{1}{t} \sum_{s=1}^t \|\nabla f(W_s)\|_*
\leq
\frac{S_t^*}{t}
+ \frac{1}{t} \sum_{s=1}^t
\|\nabla f(W_s) - M_s + L \eta_s D_s\|_*
\leq
\frac{S_t^*}{t}
+ \frac{\sqrt r}{t} \sum_{s=1}^t
\|\nabla f(W_s) - M_s + L \eta_s D_s\|_F.
\]
Then Jensen's inequality and the preceding squared-error bound give
\begin{equation}\label{eq:nuclear-confidence-sequence}
\frac{1}{t} \sum_{s=1}^t \|\nabla f(W_s)\|_*
\leq
\frac{S_t^*}{t}
+ \sqrt{
    \frac{r}{t} \sum_{s=1}^t
    \|\nabla f(W_s) - M_s + L \eta_s D_s\|_F^2
}
\leq
\frac{S_t^*}{t}
+ \sqrt{\frac{r \min\{C_t(\alpha), B_t(\alpha)\}}{t}}.
\end{equation}
The rightmost expression equals $U_t^*(\alpha)$ because $\min\{C_t(\alpha), B_t(\alpha)\} \geq 0$ on $\mathcal E_\alpha$. The bound holds for every $t \geq 1$ on this same event. Since $\Prob(\mathcal E_\alpha) \geq 1 - \alpha$, this concludes the proof.

%--------------------------------------------------------------------------------

\subsubsection{Proof of Proposition~\ref{prop:finite-variance-confidence-sequence}}

We follow the proof of Theorem~\ref{thm:observable-confidence-sequence} up to and including~\eqref{eq:momentum-error-identity}. We need a different bound on the stochastic term in~\eqref{eq:noise-event}, since we now work under Assumption~\ref{assump:finite-variance-noise}. Once this bound is established, we continue from~\eqref{eq:momentum-error-before-drift} with the new confidence contribution.

Fix $\alpha \in (0, 1)$ and recall the predictable matrices $v_s \coloneqq M_{s - 1} - \nabla f(W_s)$. In what follows, we will show that the event
\begin{equation}\label{eq:finite-variance-noise-event}
\mathcal E_\alpha
\coloneqq
\left\{
    \forall t \geq 1:\
    2 \sum_{s=1}^t \langle v_s, G_s - \nabla f(W_s) \rangle
    \leq
    \frac{1}{2} \sum_{s=1}^t \|v_s\|_F^2
    + 8 \sigma^2 \left(\frac{1}{\alpha} - 1\right)
\right\}
\end{equation}
has probability at least $1 - \alpha$. The coefficient $1/2$ is the same as in~\eqref{eq:noise-event}, so the remaining momentum and descent arguments will continue to hold with the new confidence contribution.

We will apply the Dubins--Savage inequality~\cite[Lemma~1]{wang2023catoni}. Since the predictable matrices $v_s$ need not have finite second moments, we first restrict their norms to obtain square-integrable martingales. For each integer $n \geq 1$, define
\[
Z_t^{(n)}
\coloneqq
2 \sum_{s=1}^t \mathbf{1}_{\{\|v_s\|_F \leq n\}} \langle v_s, G_s - \nabla f(W_s) \rangle,
\qquad Z_0^{(n)} \coloneqq 0.
\]
Each indicator is $\cF_{s - 1}$-measurable. Assumption~\ref{assump:finite-variance-noise} gives
\[
\E\left[\big(Z_s^{(n)} - Z_{s - 1}^{(n)}\big)^2 \middle| \cF_{s - 1}\right]
\leq
4 \sigma^2 \mathbf{1}_{\{\|v_s\|_F \leq n\}} \|v_s\|_F^2
\leq
4 \sigma^2 n^2.
\]
The increments are therefore square integrable, and their conditional means are zero by Assumption~\ref{assump:stochastic-gradients}. Thus, $\{Z_t^{(n)}\}_{t \geq 0}$ is a square-integrable martingale starting from zero.

Apply the Dubins--Savage inequality with parameters $a = 8 \sigma^2(\alpha^{-1} - 1)$ and $b = 1/(8 \sigma^2)$, which are positive since $\alpha \in (0, 1)$ and $\sigma > 0$. The preceding conditional variance bound gives
\[
b \sum_{s=1}^t \E\left[\big(Z_s^{(n)} - Z_{s - 1}^{(n)}\big)^2 \middle| \cF_{s - 1}\right]
\leq
\frac{1}{2} \sum_{s=1}^t \mathbf{1}_{\{\|v_s\|_F \leq n\}} \|v_s\|_F^2.
\]
Consequently,
\[
\Prob\left(
    \exists t \geq 1:\
    Z_t^{(n)}
    \geq
    \frac{1}{2} \sum_{s=1}^t \mathbf{1}_{\{\|v_s\|_F \leq n\}} \|v_s\|_F^2
    + 8 \sigma^2 \left(\frac{1}{\alpha} - 1\right)
\right)
\leq
\frac{1}{1 + ab}
=
\alpha.
\]
Indeed, crossing the displayed boundary implies crossing the boundary formed from the actual conditional variances, to which the Dubins--Savage inequality applies.

We now remove the restriction on the norms of $v_s$. For each integer $n \geq 1$, let $\mathcal A_n$ be the event that there exists $t \geq 1$ for which $\max_{1 \leq s \leq t}\|v_s\|_F \leq n$ and
\[
2 \sum_{s=1}^t \langle v_s, G_s - \nabla f(W_s) \rangle
>
\frac{1}{2} \sum_{s=1}^t \|v_s\|_F^2
+ 8 \sigma^2 \left(\frac{1}{\alpha} - 1\right).
\]
At such a time, every indicator through iteration $t$ equals one. Hence, $\mathcal A_n$ is contained in the crossing event for $Z_t^{(n)}$ we just bounded above, and $\Prob(\mathcal A_n) \leq \alpha$. Moreover, $\mathcal A_n \subseteq \mathcal A_{n + 1}$. Every violation of~\eqref{eq:finite-variance-noise-event} occurs at a finite time $t$, and the finitely many matrices $v_1, \ldots, v_t$ have finite norms. Thus, every such violation belongs to $\mathcal A_n$ for some integer $n$, so
\[
\mathcal E_\alpha^c
\subset
\bigcup_{n=1}^\infty \mathcal A_n,
\qquad
\Prob(\mathcal E_\alpha^c)
\leq
\lim_{n \to \infty} \Prob(\mathcal A_n)
\leq
\alpha,
\]
where the second equality follows from continuity of probability for increasing events. This proves that $\Prob(\mathcal E_\alpha) \geq 1 - \alpha$.

We now resume the proof of Theorem~\ref{thm:observable-confidence-sequence} at~\eqref{eq:momentum-error-before-drift}. On $\mathcal E_\alpha$, this inequality holds with $4 \sigma^2 \log(1/\alpha)$ replaced by $8 \sigma^2(\alpha^{-1} - 1)$. As in the original proof, we multiply by two to obtain the bound on the cumulative squared momentum error in~\eqref{eq:cumulative-momentum-error}. The confidence term therefore becomes $16 \sigma^2(\alpha^{-1} - 1)$. The direct argument leading to~\eqref{eq:cumulative-momentum-error-direct} also remains unchanged, with confidence contribution $8 \sigma^2(\alpha^{-1} - 1)$. Substituting these two bounds into~\eqref{eq:descent-reduction} gives the recursions for $C_t(\alpha)$ and $B_t(\alpha)$ with initialization~\eqref{eq:finite-variance-initialization}. In particular,
\begin{equation}\label{eq:finite-variance-joint-energy-bound}
2 L \big(f(W_{t + 1}) - f_\star\big)
+ \sum_{s=1}^t \|\nabla f(W_s) - M_s + L \eta_s D_s\|_F^2
\leq
\min\{C_t(\alpha), B_t(\alpha)\}
\end{equation}
for every $t \geq 1$ on $\mathcal E_\alpha$.

Since $f(W_{t + 1}) \geq f_\star$, the same argument used at the beginning of the proof of Theorem~\ref{thm:observable-confidence-sequence} gives
\[
\frac{1}{t} \sum_{s=1}^t \|\nabla f(W_s)\|_F
\leq
\frac{S_t}{t}
+ \sqrt{\frac{[\min\{C_t(\alpha), B_t(\alpha)\}]_+}{t}}
=
U_t(\alpha)
\]
for every $t \geq 1$ on $\mathcal E_\alpha$. Since $\Prob(\mathcal E_\alpha) \geq 1 - \alpha$, this concludes the proof.

%--------------------------------------------------------------------------------

\subsection{Proofs for Section~\ref{sec:muon}}

\subsubsection{Proof of Proposition~\ref{prop:confidence-sequence-rate}}

The minimum in the definition of the upper confidence bound gives, on every sample path,
\[
U_t(\alpha)
=
\frac{S_t}{t} + \sqrt{\frac{[\min\{C_t(\alpha), B_t(\alpha)\}]_+}{t}}
\leq
\frac{S_t}{t} + \sqrt{\frac{[C_t(\alpha)]_+}{t}}.
\]
Throughout the proof, $c > 0$ denotes a universal constant whose value may change from line to line.

\medskip
\noindent\textbf{Roadmap.} It suffices to bound the expectations of the observable center $S_t/t$ and of the radius $\sqrt{[C_t(\alpha)]_+/t}$. Both reduce to the auxiliary quantity $P_t$ defined in~\eqref{eq:rate-auxiliary-quantity} below and to the momentum errors $e_s$ defined below.
\begin{itemize}
\item  Up to bounded and nonpositive terms, $C_t(\alpha)$ equals $P_t$, so it suffices to bound $\E[P_t]$ (by Jensen's inequality).
\item  Since $S_t \leq \sum_{s \leq t} \|M_s\|_* + L \sqrt r \sum_{s \leq t} \eta_s$, it suffices to bound the momentum norms. Muon's descent inequality controls them, up to the error $\langle M_s - \nabla f(W_s), D_s \rangle$ from replacing the true gradient by the momentum, which leaves the weighted errors $\sqrt r \sum_{s \leq t} \eta_s \|e_s\|_F$.
\end{itemize}

We first verify that the chosen parameters satisfy the conditions required by the construction. By~\eqref{eq:rate-time-offset},
\[
t_0
\geq
\frac{256 L \Delta}{v^2}, \qquad t_0 \geq \frac{v^2}{L \Delta}.
\]
Consequently, the sequence $\{a_t\}_{t \geq 1}$ is decreasing with $a_t \leq 1/16$, and
\[
\frac{1}{a_{t + 1}} - \frac{1}{a_t}
=
\frac{v}{\sqrt{L \Delta} \big(\sqrt{t + 1 + t_0} + \sqrt{t + t_0}\big)}
\leq
\frac{v}{2 \sqrt{L \Delta t_0}}
\leq
\frac{1}{2}.
\]
The stepsizes are positive and deterministic, so Assumption~\ref{assump:predictability} holds.

\medskip
\noindent\textbf{Useful quantities.}

For the proof, define
\[
e_s
\coloneqq
M_s - \nabla f(W_s), \qquad s \geq 1, \qquad e_0 \coloneqq - \nabla f(W_1),
\]
and the nonnegative quantity
\begin{equation}\label{eq:rate-auxiliary-quantity}
P_t
\coloneqq
4 L \Delta \left(\frac{1}{a_1} - 1\right)
+ 2 \sum_{s=1}^t a_s \|G_s - M_{s - 1}\|_F^2
+ 4 L^2 \sum_{s=1}^t \frac{\|W_s - W_{s - 1}\|_F^2}{a_s^2}.
\end{equation}

\medskip
\noindent\textbf{An intermediate result.}

Our temporary goal is to show \eqref{eq:rate-expected-momentum-error}: $\E\left[\sum_{s=1}^t \|e_s\|_F^2\right] \leq \E[P_t], \qquad t \geq 1.$

Taking expectations in the momentum error identity~\eqref{eq:momentum-error-identity}, the inner product with the gradient noise has expectation zero by conditional unbiasedness. Hence,
\[
\frac{\E[\|e_s\|_F^2]}{a_s}
=
\left(\frac{1}{a_s} - 2\right) \E[\|M_{s - 1} - \nabla f(W_s)\|_F^2]
+ a_s \E[\|G_s - M_{s - 1}\|_F^2].
\]
The convention $W_0 = W_1$ gives
\[
M_{s - 1} - \nabla f(W_s)
=
e_{s - 1} + \nabla f(W_{s - 1}) - \nabla f(W_s), \qquad s \geq 1.
\]
Since $1/a_s - 2 \leq 1/a_s - 3/2$, inequality~\eqref{eq:young-momentum} and smoothness imply
\[
\frac{\E[\|e_s\|_F^2]}{a_s}
\leq
\left(\frac{1}{a_s} - 1\right) \E[\|e_{s - 1}\|_F^2]
+ a_s \E[\|G_s - M_{s - 1}\|_F^2]
+ \frac{2 L^2}{a_s^2} \E[\|W_s - W_{s - 1}\|_F^2].
\]
Summing over $s = 1, \ldots, t$ and collecting the momentum errors, as in the proof of Theorem~\ref{thm:observable-confidence-sequence}, yields
\begin{multline*}
\sum_{s=1}^{t - 1} \left(\frac{1}{a_s} - \frac{1}{a_{s + 1}} + 1\right) \E[\|e_s\|_F^2] + \frac{\E[\|e_t\|_F^2]}{a_t} \\
\leq
\left(\frac{1}{a_1} - 1\right) \|e_0\|_F^2
+ \sum_{s=1}^t a_s \E[\|G_s - M_{s - 1}\|_F^2]
+ 2 L^2 \sum_{s=1}^t \frac{\E[\|W_s - W_{s - 1}\|_F^2]}{a_s^2}.
\end{multline*}
Every coefficient on the left-hand side is at least $1/2$. Moreover, smoothness and~\eqref{eq:initial-suboptimality} give $\|e_0\|_F^2 \leq 2 L \Delta$. Then we reach the desired result:
\begin{equation}\label{eq:rate-expected-momentum-error}
\E\left[\sum_{s=1}^t \|e_s\|_F^2\right]
\leq
\E[P_t], \qquad t \geq 1.
\end{equation}
%The quantity $P_t$ is used only in the proof. It collects the nonnegative terms of the recursion for $C_t(\alpha)$ that control the momentum error.

\medskip
\noindent\textbf{Bounding $\E[P_t]$.} We will now bound $\E[P_t]$ using the variance assumption and the chosen schedules. Write
\[
G_s - M_{s - 1}
=
G_s - \nabla f(W_s) + \nabla f(W_s) - M_{s - 1}.
\]
The second difference is $\cF_{s - 1}$-measurable, so the cross term in the squared norm has conditional expectation zero. Conditional unbiasedness therefore gives
\begin{align*}
\E[\|G_s - M_{s - 1}\|_F^2 \mid \cF_{s - 1}] & = \E[\|G_s - \nabla f(W_s)\|_F^2 \mid \cF_{s - 1}] + \|M_{s - 1} - \nabla f(W_s)\|_F^2 \\
& \leq v^2 + 2 \|e_{s - 1}\|_F^2 + 2 L^2 \|W_s - W_{s - 1}\|_F^2.
\end{align*}
The last inequality uses the preceding decomposition of $M_{s - 1} - \nabla f(W_s)$, the inequality $\|A + B\|_F^2 \leq 2 \|A\|_F^2 + 2 \|B\|_F^2$, and smoothness. Substituting into~\eqref{eq:rate-auxiliary-quantity} and taking expectations, we obtain
\begin{align*}
\E[P_t] &\leq 4 L \Delta \left(\frac{1}{a_1} - 1\right) + 2 v^2 \sum_{s=1}^t a_s + 4 \sum_{s=1}^t a_s \E[\|e_{s - 1}\|_F^2] \\
&{}+ 4 L^2 \sum_{s=1}^t a_s \E[\|W_s - W_{s - 1}\|_F^2] + 4 L^2 \sum_{s=1}^t \frac{\E[\|W_s - W_{s - 1}\|_F^2]}{a_s^2}.
\end{align*}
The momentum error term can be absorbed into the left-hand side. Indeed, $4 a_s \leq 1/4$ and~\eqref{eq:rate-expected-momentum-error} imply
\[
4 \sum_{s=1}^t a_s \E[\|e_{s - 1}\|_F^2]
\leq
\frac{1}{4} \left(\|e_0\|_F^2
+ \sum_{s=1}^{t - 1} \E[\|e_s\|_F^2]\right)
\leq
\frac{1}{4} \left(\|e_0\|_F^2 + \E[P_t]\right)
\leq
\frac{L \Delta}{2} + \frac{\E[P_t]}{4}.
\]
Moving $\E[P_t]/4$ to the left and using $a_s \leq a_s^{-2}$ gives
\[
\frac{3}{4} \E[P_t]
\leq
4 L \Delta \left(\frac{1}{a_1} - 1\right) + \frac{L \Delta}{2}
+ 2 v^2 \sum_{s=1}^t a_s
+ 8 L^2 \sum_{s=1}^t \frac{\E[\|W_s - W_{s - 1}\|_F^2]}{a_s^2}.
\]
Since $W_0 = W_1$ and $\|W_s - W_{s - 1}\|_F^2 \leq r \eta_{s - 1}^2$ for $s \geq 2$, we conclude that
\begin{equation}\label{eq:rate-auxiliary-before-schedule}
\E[P_t]
\leq
c \left(\frac{L \Delta}{a_1}
+ v^2 \sum_{s=1}^t a_s
+ L^2 r \sum_{s=2}^t \frac{\eta_{s - 1}^2}{a_s^2}\right).
\end{equation}
The schedules in~\eqref{eq:rate-schedule} balance the last two contributions. More explicitly, $v^2 a_s = v \sqrt{L \Delta}/\sqrt{s + t_0}$, while, for $s \geq 2$,
\[
L^2 r \frac{\eta_{s - 1}^2}{a_s^2}
=
v \sqrt{L \Delta} \frac{s + t_0}{(s - 1 + t_0)^{3/2}}
=
\frac{v \sqrt{L \Delta}}{\sqrt{s + t_0}} \left(\frac{s + t_0}{s - 1 + t_0}\right)^{3/2}
\leq
\frac{3 v \sqrt{L \Delta}}{\sqrt{s + t_0}},
\]
where the last inequality uses $(s + t_0)/(s - 1 + t_0) \leq 2$ and $2^{3/2} < 3$. Also, $L \Delta/a_1 = v \sqrt{L \Delta} \sqrt{1 + t_0}$, and an integral comparison gives
\[
\sum_{s=1}^t \frac{1}{\sqrt{s + t_0}}
\leq
2 \big(\sqrt{t + t_0} - \sqrt{t_0}\big).
\]
Substituting these estimates into~\eqref{eq:rate-auxiliary-before-schedule} and using $\sqrt{1 + t_0} \leq \sqrt{t + t_0}$ for $t \geq 1$ therefore yields
\begin{equation}\label{eq:rate-auxiliary-bound}
\E[P_t]
\leq
c v \sqrt{L \Delta} \sqrt{t + t_0}, \qquad t \geq 1.
\end{equation}

\medskip
\noindent\textbf{Bounding $\E[S_t]$.} We can now bound $S_t/t$. The triangle inequality and the comparisons $\|M_s\|_F \leq \|M_s\|_*$ and $\|D_s\|_F \leq \sqrt r$ give
\[
\|M_s - L \eta_s D_s\|_F
\leq
\|M_s\|_F + L \eta_s \|D_s\|_F
\leq
\|M_s\|_* + L \eta_s \sqrt r.
\]
Moreover, another integral comparison yields
\[
\sum_{s=1}^t \eta_s
\leq
\frac{4 \Delta^{3/4}}{L^{1/4} \sqrt{r v}} (t + t_0)^{1/4}.
\]
Consequently,
\[
\E\left[\frac{S_t}{t}\right]
\leq
\frac{1}{t} \E\left[\sum_{s=1}^t \|M_s\|_F\right] + \frac{4 (L \Delta)^{3/4}}{\sqrt v} \frac{(t + t_0)^{1/4}}{t}.
\]

To control the sum of nuclear norms, we now combine the momentum error estimate with the polar-descent argument used in the proof of \cite[Theorem~4.1]{shen2025convergence}, retaining the varying stepsizes and observed ranks. Indeed, the polar identities in~\eqref{eq:polar-identities} give
\[
\langle \nabla f(W_s), D_s \rangle
=
\|M_s\|_* - \langle e_s, D_s \rangle
\geq
\|M_s\|_* - \sqrt r \|e_s\|_F.
\]
Applying smoothness to the Muon update and using this inequality, we obtain
\[
f(W_{s + 1})
\leq
f(W_s) - \eta_s \|M_s\|_* + \sqrt r \eta_s \|e_s\|_F + \frac{L}{2} \eta_s^2 \rank(M_s).
\]
Rearranging and summing over $s = 1, \ldots, t$, the objective values telescope. Since $f(W_1) - f(W_{t + 1}) \leq f(W_1) - f_\star \leq \Delta$, we obtain
\begin{equation}\label{eq:rate-polar-descent}
\sum_{s=1}^t \eta_s \|M_s\|_*
\leq
\Delta + \frac{L}{2} \sum_{s=1}^t \eta_s^2 \rank(M_s) + \sqrt r \sum_{s=1}^t \eta_s \|e_s\|_F.
\end{equation}
The squared-update contribution is bounded uniformly in $t$. An integral comparison gives $\sum_{s=1}^t (s + t_0)^{-3/2} \leq 2/\sqrt{t_0}$. Using $\rank(M_s) \leq r$, the expression for $\eta_s$, and $\sqrt{t_0} \geq 16 \sqrt{L \Delta}/v$, it follows that
\begin{equation}\label{eq:rate-squared-updates}
\frac{L}{2} \sum_{s=1}^t \eta_s^2 \rank(M_s)
\leq
\frac{\sqrt L \Delta^{3/2}}{2 v} \sum_{s=1}^t (s + t_0)^{-3/2}
\leq
\frac{\sqrt L \Delta^{3/2}}{v \sqrt{t_0}}
\leq
\frac{\Delta}{16}.
\end{equation}

Taking expectations in~\eqref{eq:rate-polar-descent}  and using~\eqref{eq:rate-squared-updates}, we find
\[
\E\left[\sum_{s=1}^t \eta_s \|M_s\|_*\right]
\leq
2 \Delta + \sqrt r \E\left[\sum_{s=1}^t \eta_s \|e_s\|_F\right].
\]
Since $\eta_s \geq \eta_t$ for $s \leq t$, the unweighted sum satisfies
\[
\eta_t \E\left[\sum_{s=1}^t \|M_s\|_*\right]
\leq
\E\left[\sum_{s=1}^t \eta_s \|M_s\|_*\right].
\]
Dividing by $t \eta_t$ therefore gives

\begin{equation}\label{eq:temp_s_t}
\E\left[\frac{1}{t} \sum_{s=1}^t \|M_s\|_*\right]
\leq
\frac{1}{t \eta_t} \left(2 \Delta + \sqrt r \E\left[\sum_{s=1}^t \eta_s \|e_s\|_F\right]\right).
\end{equation}

We need to control the momentum errors weighted by the stepsizes. Cauchy--Schwarz gives $\E\left[\sum_{j=1}^s \|e_j\|_F\right] \leq \E\left[\sqrt{s \sum_{j=1}^s \|e_j\|_F^2}\right]$. Combining this inequality with Jensen's inequality,~\eqref{eq:rate-expected-momentum-error}, and~\eqref{eq:rate-auxiliary-bound}, we obtain
\[
\E\left[\sum_{j=1}^s \|e_j\|_F\right]
\leq
\sqrt{s \E[P_s]}
\leq
c (L \Delta v^2)^{1/4} \sqrt{s} (s + t_0)^{1/4}
\leq
c (L \Delta v^2)^{1/4} (s + t_0)^{3/4}.
\]
Summation by parts gives
\[
\E\left[\sum_{s=1}^t \eta_s \|e_s\|_F\right]
=
\eta_t \E\left[\sum_{j=1}^t \|e_j\|_F\right] + \sum_{s=1}^{t - 1} (\eta_s - \eta_{s + 1}) \E\left[\sum_{j=1}^s \|e_j\|_F\right].
\]
The stepsizes are decreasing, so every coefficient on the right-hand side is nonnegative and we may apply the preceding bound to each cumulative error. For the first term, the powers of $t + t_0$ cancel:
\[
\eta_t \E\left[\sum_{j=1}^t \|e_j\|_F\right]
\leq
\frac{\Delta^{3/4}}{L^{1/4} \sqrt{r v} (t + t_0)^{3/4}} c (L \Delta v^2)^{1/4} (t + t_0)^{3/4}
=
\frac{c \Delta}{\sqrt r}.
\]
For the remaining terms, the mean value theorem implies
\[
0
\leq
\eta_s - \eta_{s + 1}
\leq
\frac{3 \Delta^{3/4}}{4 L^{1/4} \sqrt{r v}} (s + t_0)^{-7/4},
\]
and hence
\[
(\eta_s - \eta_{s + 1}) \E\left[\sum_{j=1}^s \|e_j\|_F\right]
\leq
\frac{c \Delta}{\sqrt r} (s + t_0)^{-7/4} (s + t_0)^{3/4}
=
\frac{c \Delta}{\sqrt r (s + t_0)}.
\]
Combining these estimates and using $\sum_{s=1}^{t - 1} (s + t_0)^{-1} \leq \log(1 + t/t_0)$, we obtain
\begin{equation}\label{eq:rate-weighted-momentum-error}
\E\left[\sum_{s=1}^t \eta_s \|e_s\|_F\right]
\leq
\frac{c \Delta}{\sqrt r} \left[1 + \log\left(1 + \frac{t}{t_0}\right)\right].
\end{equation}
This is the upper bound we need. Therefore plugging this in \eqref{eq:temp_s_t} yields:

\begin{equation}\label{eq:rate-average-momentum}
\frac{1}{t} \E\left[\sum_{s=1}^t \|M_s\|_*\right]
\leq
c \sqrt r (L \Delta v^2)^{1/4} \frac{(t + t_0)^{3/4}}{t} \left[1 + \log\left(1 + \frac{t}{t_0}\right)\right].
\end{equation}

Consequently,
\begin{equation}\label{eq:rate-observable-average}
\E\left[\frac{S_t}{t}\right]
\leq
c \sqrt r (L \Delta v^2)^{1/4} \frac{(t + t_0)^{3/4}}{t} \left[1 + \log\left(1 + \frac{t}{t_0}\right)\right]
+ \frac{4 (L \Delta)^{3/4}}{\sqrt v} \frac{(t + t_0)^{1/4}}{t}.
\end{equation}

\medskip
\noindent\textbf{Controlling the approximation-error term.} We use $C_t(\alpha)$ to bound the remaining approximation-error term. The definition of $P_t$ and the recursion~\eqref{eq:observable-recursion} give the exact identity
\[
C_t(\alpha)
=
P_t + 2 L \Delta + 8 \sigma^2 \log(1/\alpha)
- 2 L \sum_{s=1}^t \eta_s \|M_s\|_*
+ 2 L^2 \sum_{s=1}^t \eta_s^2 \rank(M_s).
\]
Dropping the nonpositive term and using $2 L^2 \sum_{s=1}^t \eta_s^2 \rank(M_s) \leq L \Delta/4$, which follows from~\eqref{eq:rate-squared-updates}, we obtain
\[
[C_t(\alpha)]_+
\leq
P_t + 3 L \Delta + 8 \sigma^2 \log(1/\alpha).
\]
This inequality holds on every sample path, since its right-hand side is nonnegative. Jensen's inequality and the inequality $\sqrt{x + y} \leq \sqrt{x} + \sqrt{y}$ for $x, y \geq 0$ now give
\[
\E\left[\sqrt{\frac{[C_t(\alpha)]_+}{t}}\right]
\leq
\sqrt{\frac{\E[P_t] + 3 L \Delta + 8 \sigma^2 \log(1/\alpha)}{t}}
\leq
\sqrt{\frac{\E[P_t]}{t}}
+ \sqrt{\frac{3 L \Delta}{t}}
+ \sigma \sqrt{\frac{8 \log(1/\alpha)}{t}}.
\]
Substituting~\eqref{eq:rate-auxiliary-bound}, we obtain
\begin{equation}\label{eq:rate-approximation-error}
\E\left[\sqrt{\frac{[C_t(\alpha)]_+}{t}}\right]
\leq
c (L \Delta v^2)^{1/4} \frac{(t + t_0)^{1/4}}{\sqrt t}
+ \sqrt{\frac{3 L \Delta}{t}}
+ \sigma \sqrt{\frac{8 \log(1/\alpha)}{t}}.
\end{equation}

We finally combine~\eqref{eq:rate-observable-average} and~\eqref{eq:rate-approximation-error}. For $t \geq t_0$, we have $t + t_0 \leq 2t$ and
\[
\frac{\sqrt{L \Delta}}{v \sqrt t}
\leq
\frac{1}{16}.
\]
These inequalities allow us to compare every term with $(L \Delta v^2/t)^{1/4}$. In particular,
\begin{align*}
\frac{(L \Delta)^{3/4}}{\sqrt v} \frac{(t + t_0)^{1/4}}{t} & \leq 2^{1/4} \left(\frac{L \Delta v^2}{t}\right)^{1/4} \frac{\sqrt{L \Delta}}{v \sqrt t} \leq c \left(\frac{L \Delta v^2}{t}\right)^{1/4}, \\
\sqrt{\frac{L \Delta}{t}} & = \left(\frac{L \Delta v^2}{t}\right)^{1/4} \left(\frac{\sqrt{L \Delta}}{v \sqrt t}\right)^{1/2} \leq c \left(\frac{L \Delta v^2}{t}\right)^{1/4}.
\end{align*}
Also,
\[
(L \Delta v^2)^{1/4} \frac{(t + t_0)^{1/4}}{\sqrt t}
\leq
2^{1/4} \left(\frac{L \Delta v^2}{t}\right)^{1/4},
\]
while the leading term in~\eqref{eq:rate-observable-average} is bounded by
\[
c \left(\frac{r^2 L \Delta v^2}{t}\right)^{1/4} \left[1 + \log\left(1 + \frac{t}{t_0}\right)\right].
\]
Since $r \geq 1$ and the logarithmic factor is at least one, all terms except the explicit confidence contribution can therefore be absorbed into this leading bound. Combining these estimates with the initial bound on $U_t(\alpha)$ and choosing a sufficiently large universal constant $K$ proves~\eqref{eq:frobenius-certificate-rate}.

%-------------------------------------------------------------------------------

\subsubsection{Proof of Corollary~\ref{cor:nuclear-certificate-rate}}

We use the estimates established in the proof of Proposition~\ref{prop:confidence-sequence-rate}. Since $\|D_s\|_* = \rank(M_s) \leq r$, the triangle inequality and the bound on $\sum_{s=1}^t \eta_s$ give
\[
\E\left[\frac{S_t^*}{t}\right] \leq \frac{1}{t} \E\left[\sum_{s=1}^t \|M_s\|_*\right] + \frac{L r}{t} \sum_{s=1}^t \eta_s \leq \frac{1}{t} \E\left[\sum_{s=1}^t \|M_s\|_*\right] + \frac{4 \sqrt{r} (L \Delta)^{3/4}}{\sqrt{v}} \frac{(t + t_0)^{1/4}}{t}.
\]
The first term is controlled directly by~\eqref{eq:rate-average-momentum}. For the approximation-error term, we have, on every sample path,
\[
\sqrt{\frac{r \bigl[\min\{C_t(\alpha), B_t(\alpha)\}\bigr]_+}{t}} \leq \sqrt{r} \sqrt{\frac{[C_t(\alpha)]_+}{t}}.
\]
Its expectation is therefore controlled by multiplying~\eqref{eq:rate-approximation-error} by $\sqrt{r}$.

It remains to combine these estimates. For $t \geq t_0$, we have $t + t_0 \leq 2t$ and $\sqrt{L \Delta}/(v \sqrt{t}) \leq 1/16$. Using these inequalities, the additional term in the bound for $\E[S_t^*/t]$ is bounded by a universal constant times $(r^2 L \Delta v^2/t)^{1/4}$. The same holds for the first two terms on the right-hand side of~\eqref{eq:rate-approximation-error} after multiplication by $\sqrt{r}$. The explicit confidence contribution is
\[
\sigma \sqrt{\frac{8 r \log(1/\alpha)}{t}}.
\]
Recalling the definition of $U_t^*(\alpha)$ in~\eqref{eq:nuclear-observable-recursion} and choosing a sufficiently large universal constant $K$ therefore proves~\eqref{eq:nuclear-certificate-rate}.

%-------------------------------------------------------------------------------

\subsubsection{Proof of Proposition~\ref{prop:trajectory-adaptive-decay}}

Fix $\alpha \in (0, 1)$. We will bound $U_t(\alpha)$ in terms of $\sum_{s=1}^t \|G_s\|_F^2$. For this, we first use the momentum recursion to obtain an inequality that will control both the observable center and the approximation-error term. The argument holds on every trajectory.

Expanding the squared norm in the identity $M_s = (1 - a_s) M_{s - 1} + a_s G_s$ gives
\[
\frac{\|M_s\|_F^2}{a_s}
=
\left(\frac{1}{a_s} - 1\right) \|M_{s - 1}\|_F^2 + \|G_s\|_F^2 - (1 - a_s) \|G_s - M_{s - 1}\|_F^2.
\]
Summing over $s = 1, \ldots, t$, collecting the momentum terms, and using $M_0 = 0$, we obtain
\[
\sum_{s=1}^{t - 1} \left(\frac{1}{a_s} - \frac{1}{a_{s + 1}} + 1\right) \|M_s\|_F^2
+ \frac{\|M_t\|_F^2}{a_t} + \sum_{s=1}^t (1 - a_s) \|G_s - M_{s - 1}\|_F^2
=
\sum_{s=1}^t \|G_s\|_F^2.
\]
The offset in~\eqref{eq:rate-time-offset} satisfies $\sqrt{t_0} \geq 16 \sqrt{L \Delta}/v$ and $\sqrt{t_0} \geq v/\sqrt{L \Delta}$. Thus, $a_s \leq 1/16$ and
\[
\frac{1}{a_{s + 1}} - \frac{1}{a_s}
=
\frac{v}{\sqrt{L \Delta}\big(\sqrt{s + 1 + t_0} + \sqrt{s + t_0}\big)}
\leq
\frac{v}{2 \sqrt{L \Delta} \sqrt{t_0}}
\leq
\frac{1}{2}.
\]
Every coefficient on the left-hand side of the preceding sum identity is therefore at least $1/2$, which gives
\begin{equation}\label{eq:adaptive-momentum-bound}
\sum_{s=1}^t \|M_s\|_F^2 + \sum_{s=1}^t \|G_s - M_{s - 1}\|_F^2
\leq
2 \sum_{s=1}^t \|G_s\|_F^2.
\end{equation}

We next relate these two sums to the quantities in the certificate. Since $D_s = \polar(M_s)$, we have $\langle M_s, D_s \rangle = \|M_s\|_*$ and $\|D_s\|_F^2 = \rank(M_s)$. Hence,
\[
\|M_s - L \eta_s D_s\|_F^2
=
\|M_s\|_F^2 - 2 L \eta_s \|M_s\|_* + L^2 \eta_s^2 \rank(M_s)
\leq
\|M_s\|_F^2 + L^2 \eta_s^2 \rank(M_s).
\]
Cauchy--Schwarz therefore gives
\begin{equation}\label{eq:adaptive-center-bound}
\frac{S_t^2}{t}
\leq
\sum_{s=1}^t \|M_s - L \eta_s D_s\|_F^2
\leq
\sum_{s=1}^t \|M_s\|_F^2 + L^2 \sum_{s=1}^t \eta_s^2 \rank(M_s).
\end{equation}
For the approximation-error term, we use the recursion for $B_t(\alpha)$ in~\eqref{eq:observable-recursion}. Since $a_s^2 + 2(1 - a_s)^2 \leq 2$, dropping the nonpositive contribution $-2 L \eta_s \|M_s\|_*$ gives
\begin{equation}\label{eq:adaptive-radius-bound}
[B_t(\alpha)]_+
\leq
B_0(\alpha) + 2 \sum_{s=1}^t \|G_s - M_{s - 1}\|_F^2 + 2 L^2 \sum_{s=1}^t \eta_s^2 \rank(M_s).
\end{equation}
The right-hand side is nonnegative, so taking the positive part on the left preserves the inequality.

We now combine the two bounds. By~\eqref{eq:observable-confidence-sequences} and $[\min\{C_t(\alpha), B_t(\alpha)\}]_+ \leq [B_t(\alpha)]_+$,
\[
t U_t(\alpha)^2
\leq
\left(\frac{S_t}{\sqrt{t}} + \sqrt{[B_t(\alpha)]_+}\right)^2
\leq
3 \frac{S_t^2}{t} + \frac{3}{2} [B_t(\alpha)]_+.
\]
The last inequality uses $(x + y)^2 \leq 3 x^2 + \frac{3}{2} y^2$. We use these coefficients so that the momentum and discrepancy sums in~\eqref{eq:adaptive-center-bound}--\eqref{eq:adaptive-radius-bound} have the same coefficient. We can then apply~\eqref{eq:adaptive-momentum-bound}. Substituting these estimates, we obtain
\begin{align*}
t U_t(\alpha)^2
&\leq 3 \sum_{s=1}^t \big(\|M_s\|_F^2 + \|G_s - M_{s - 1}\|_F^2\big) + \frac{3}{2} B_0(\alpha) + 6 L^2 \sum_{s=1}^t \eta_s^2 \rank(M_s) \\
&\leq 6 \sum_{s=1}^t \|G_s\|_F^2 + 3 L \Delta + 6 \sigma^2 \log(1/\alpha) + 6 L^2 \sum_{s=1}^t \eta_s^2 \rank(M_s),
\end{align*}
where the last inequality also uses $B_0(\alpha) = 2 L \Delta + 4 \sigma^2 \log(1/\alpha)$.

It remains to control the squared-update contribution. The stepsizes in~\eqref{eq:rate-schedule} and the bound $\rank(M_s) \leq r$ give
\[
L^2 \sum_{s=1}^t \eta_s^2 \rank(M_s)
\leq
\frac{(L \Delta)^{3/2}}{v} \sum_{s=1}^t (s + t_0)^{-3/2}
\leq
\frac{2 (L \Delta)^{3/2}}{v \sqrt{t_0}}
\leq
\frac{L \Delta}{8}.
\]
The second inequality follows from an integral comparison, and the last uses $\sqrt{t_0} \geq 16 \sqrt{L \Delta}/v$. Substituting this estimate and using $3 + 6/8 \leq 6$, we conclude that
\[
t U_t(\alpha)^2
\leq
6\left(L \Delta + \sigma^2 \log(1/\alpha) + \sum_{s=1}^t \|G_s\|_F^2\right).
\]
Dividing by $t$ and taking square roots proves~\eqref{eq:trajectory-adaptive-decay}.

Finally, if $\sum_{s=1}^{\infty} \|G_s\|_F^2 < \infty$, then
\[
\sup_{t \geq 1} \sqrt{t} U_t(\alpha)
\leq
\sqrt{6\left(L \Delta + \sigma^2 \log(1/\alpha) + \sum_{s=1}^{\infty} \|G_s\|_F^2\right)}
<
\infty.
\]
This proves the asserted $\mathcal O(t^{-1/2})$ decay for fixed problem parameters and confidence level.

%--------------------------------------------------------------------------------

\subsubsection{Proof of Lemma~\ref{lem:full-rank-certificate-comparison}}

Fix $\alpha \in (0, 1)$ and a trajectory satisfying the conditions of the lemma. In what follows, we will show that
\begin{equation}\label{eq:full-rank-proof-limits}
\lim_{t \to \infty} \frac{C_t(\alpha)}{\sqrt{t}} = 8 v \sqrt{L \Delta}, \qquad \lim_{t \to \infty} \frac{S_t}{t^{3/4}} = 0.
\end{equation}
This will be enough to conclude. Indeed, the first limit implies that $C_t(\alpha) > 0$ for all sufficiently large $t$, so
\[
t^{1/4}\left(\frac{S_t}{t} + \sqrt{\frac{[C_t(\alpha)]_+}{t}}\right)
=
\frac{S_t}{t^{3/4}} + \sqrt{\frac{C_t(\alpha)}{\sqrt{t}}}
\longrightarrow
2 \sqrt{2} (L \Delta v^2)^{1/4},
\]
which is the claimed limit.

We now prove~\eqref{eq:full-rank-proof-limits}. By~\eqref{eq:adaptive-momentum-bound} from the proof of Proposition~\ref{prop:trajectory-adaptive-decay}, we have
\[
\sum_{s=1}^{\infty} \|M_s\|_F^2 + \sum_{s=1}^{\infty} \|G_s - M_{s - 1}\|_F^2
\leq
2 \sum_{s=1}^{\infty} \|G_s\|_F^2
<
\infty.
\]
The schedule~\eqref{eq:rate-schedule} gives $\sum_{s=1}^{\infty} \eta_s^2 < \infty$. Since $a_s \leq 1/2$ and $\rank(M_s) \leq r$, it follows that
\[
\sum_{s=1}^{\infty} a_s \|G_s - M_{s - 1}\|_F^2 < \infty, \qquad \sum_{s=1}^{\infty} \eta_s^2 \rank(M_s) < \infty.
\]
Then, using $\|M_s\|_* \leq \sqrt r \|M_s\|_F$ and Cauchy--Schwarz,
\[
\sum_{s=1}^{\infty} \eta_s \|M_s\|_*
\leq
\sqrt r \left(\sum_{s=1}^{\infty} \eta_s^2\right)^{1/2} \left(\sum_{s=1}^{\infty} \|M_s\|_F^2\right)^{1/2}
<
\infty.
\]
Thus, in the recursion for $C_t(\alpha)$, the only sum that can grow without bound is the one involving $\|W_s - W_{s - 1}\|_F^2/a_s^2$.

Under the full-rank assumption,~\eqref{eq:muon-update-length} gives $\|W_s - W_{s - 1}\|_F^2 = r \eta_{s - 1}^2$ for every $s \geq 2$. The term $\|W_1 - W_0\|_F^2$ is zero by the convention $W_0 = W_1$. Substituting into the recursion for $C_t(\alpha)$ in~\eqref{eq:observable-recursion}, we obtain
\[
C_t(\alpha)
=
4 L^2 r \sum_{s=2}^t \frac{\eta_{s - 1}^2}{a_s^2} + \mathcal O(1)
=
4 v \sqrt{L \Delta} \sum_{s=2}^t \frac{s + t_0}{(s - 1 + t_0)^{3/2}} + \mathcal O(1),
\]
where the second equality follows from~\eqref{eq:rate-schedule}. Here $\mathcal O(1)$ accounts for the initial value and the sums shown to be bounded. To evaluate the remaining sum, observe that
\[
\frac{s + t_0}{(s - 1 + t_0)^{3/2}}
=
\frac{1}{\sqrt{s - 1 + t_0}} + \frac{1}{(s - 1 + t_0)^{3/2}}.
\]
An integral comparison gives $\sum_{s=2}^t (s - 1 + t_0)^{-1/2} = 2 \sqrt{t} + \mathcal O(1)$, while the sum of the second terms remains bounded. Substituting and dividing by $\sqrt{t}$ proves the first limit in~\eqref{eq:full-rank-proof-limits}.

It remains to show that $S_t/t^{3/4} \to 0$. By~\eqref{eq:adaptive-center-bound},
\[
0 \leq \frac{S_t}{t}
\leq
\frac{1}{\sqrt{t}} \left(\sum_{s=1}^{\infty} \|M_s\|_F^2 + L^2 r \sum_{s=1}^{\infty} \eta_s^2\right)^{1/2}
=
\mathcal O(t^{-1/2}).
\]
The two sums on the right are finite, as shown earlier. Multiplying by $t^{1/4}$ proves the second limit in~\eqref{eq:full-rank-proof-limits}, completing the proof.

%--------------------------------------------------------------------------------

\subsubsection{Proof of Lemma~\ref{lem:persistent-noise-certificate-comparison}}

Fix $\alpha \in (0, 1)$ and a trajectory satisfying the conditions of the lemma. The two bounds share the term $S_t/t$, while their square-root terms depend on $C_t(\alpha)/t$ and $B_t(\alpha)/t$. It is therefore enough to prove that
\begin{equation}\label{eq:persistent-proof-limits}
\frac{S_t}{t} \to 0, \qquad \frac{C_t(\alpha)}{t} \to 0, \qquad \frac{B_t(\alpha)}{t} \to 2 \nu^2
\end{equation}
as $t \to \infty$. Taking positive parts and square roots in the last two limits then gives the claim.

The limit of $S_t/t$ follows directly from~\eqref{eq:adaptive-center-bound}. Indeed, $\sum_{s=1}^{\infty} \eta_s^2 < \infty$ under~\eqref{eq:rate-schedule}, and $\rank(M_s) \leq r$, so
\[
0 \leq \frac{S_t}{t}
\leq
\sqrt{\frac{1}{t} \sum_{s=1}^t \|M_s\|_F^2 + \frac{L^2}{t} \sum_{s=1}^t \eta_s^2 \rank(M_s)}
\longrightarrow
0,
\]
where we used the assumed limit of $t^{-1} \sum_{s=1}^t \|M_s\|_F^2$.

The two recursions involve $\|G_s - M_{s - 1}\|_F^2$, whereas the assumption concerns $\|G_s\|_F^2$. We first show that these quantities have the same limiting average. Since $M_0 = 0$,
\[
0 \leq \frac{1}{t} \sum_{s=1}^t \|M_{s - 1}\|_F^2
\leq
\frac{1}{t} \sum_{s=1}^t \|M_s\|_F^2
\longrightarrow
0.
\]
Then, by Cauchy--Schwarz,
\[
\left|\frac{1}{t} \sum_{s=1}^t \langle G_s, M_{s - 1} \rangle\right|
\leq
\left(\frac{1}{t} \sum_{s=1}^t \|G_s\|_F^2\right)^{1/2} \left(\frac{1}{t} \sum_{s=1}^t \|M_{s - 1}\|_F^2\right)^{1/2}
\longrightarrow
0.
\]
Expanding the squared norm therefore gives
\begin{equation}\label{eq:persistent-average-discrepancy}
\frac{1}{t} \sum_{s=1}^t \|G_s - M_{s - 1}\|_F^2
=
\frac{1}{t} \sum_{s=1}^t \|G_s\|_F^2 + \frac{1}{t} \sum_{s=1}^t \|M_{s - 1}\|_F^2 - \frac{2}{t} \sum_{s=1}^t \langle G_s, M_{s - 1} \rangle
\longrightarrow
\nu^2.
\end{equation}

In $C_t(\alpha)$, these squared norms are multiplied by $2 a_s$. Since $a_s$ decreases to zero, their weighted average also tends to zero. To see this, fix an integer $n \geq 1$. For every $t \geq n$,
\[
0 \leq \frac{1}{t} \sum_{s=1}^t a_s \|G_s - M_{s - 1}\|_F^2
\leq
\frac{1}{t} \sum_{s=1}^{n - 1} a_s \|G_s - M_{s - 1}\|_F^2 + \frac{a_n}{t} \sum_{s=n}^t \|G_s - M_{s - 1}\|_F^2.
\]
The first term on the right tends to zero, while the second tends to $a_n \nu^2$ by~\eqref{eq:persistent-average-discrepancy}. Taking the upper limit as $t \to \infty$ and then letting $n \to \infty$ proves that $t^{-1} \sum_{s=1}^t a_s \|G_s - M_{s - 1}\|_F^2 \to 0$. The coefficient in $B_t(\alpha)$ is $a_s^2 + 2(1 - a_s)^2 = 2 - 4 a_s + 3 a_s^2$. Since $a_s^2 \leq a_s$, the terms with $a_s$ and $a_s^2$ both vanish after averaging, leaving twice the limit in~\eqref{eq:persistent-average-discrepancy}. Thus,
\begin{equation}\label{eq:persistent-weighted-discrepancies}
\frac{2}{t} \sum_{s=1}^t a_s \|G_s - M_{s - 1}\|_F^2 \to 0, \qquad \frac{1}{t} \sum_{s=1}^t \big[a_s^2 + 2(1 - a_s)^2\big] \|G_s - M_{s - 1}\|_F^2 \to 2 \nu^2.
\end{equation}

The remaining terms in~\eqref{eq:observable-recursion} do not affect either limit. For the sum of squared updates, we have
\[
0 \leq \frac{1}{t} \sum_{s=1}^t \eta_s^2 \rank(M_s)
\leq
\frac{r}{t} \sum_{s=1}^{\infty} \eta_s^2
\longrightarrow
0.
\]
Also, using $\|M_s\|_* \leq \sqrt r \|M_s\|_F$ and Cauchy--Schwarz,
\[
0 \leq \frac{1}{t} \sum_{s=1}^t \eta_s \|M_s\|_*
\leq
\sqrt r \left(\frac{1}{t} \sum_{s=1}^t \eta_s^2\right)^{1/2} \left(\frac{1}{t} \sum_{s=1}^t \|M_s\|_F^2\right)^{1/2}
\longrightarrow
0.
\]
The sum involving $\|W_s - W_{s - 1}\|_F^2/a_s^2$ appears only in $C_t(\alpha)$. Since $W_0 = W_1$,~\eqref{eq:muon-update-length} and~\eqref{eq:rate-schedule} give
\[
0 \leq \frac{4 L^2}{t} \sum_{s=1}^t \frac{\|W_s - W_{s - 1}\|_F^2}{a_s^2}
\leq
\frac{4 L^2 r}{t} \sum_{s=2}^t \frac{\eta_{s - 1}^2}{a_s^2}
=
\frac{4 v \sqrt{L \Delta}}{t} \sum_{s=2}^t \frac{s + t_0}{(s - 1 + t_0)^{3/2}}
\longrightarrow
0.
\]
Here the last sum is $\mathcal O(\sqrt{t})$, as shown in the proof of Lemma~\ref{lem:full-rank-certificate-comparison}. The initial values are fixed, so $C_0(\alpha)/t$ and $B_0(\alpha)/t$ also tend to zero. Substituting these limits and~\eqref{eq:persistent-weighted-discrepancies} into the two recursions proves~\eqref{eq:persistent-proof-limits}, and hence the lemma.

For the scalar example following the lemma, conditional unbiasedness and the noise bounds follow from the independent symmetric signs, and $G_s^2 = v^2$ for every $s$. The only condition that still needs verification is $t^{-1} \sum_{s=1}^t M_s^2 \to 0$ almost surely. The momentum recursion and $M_0 = 0$ give $|M_s| \leq v$. Squaring the recursion and dividing by $a_s$ gives
\[
\frac{M_s^2}{a_s}
=
\left(\frac{1}{a_s} - 2 + a_s\right) M_{s - 1}^2 + 2 v (1 - a_s) M_{s - 1} \zeta_s + a_s v^2.
\]
Summing this identity and shifting the index in the terms involving $M_{s - 1}^2$ gives
\[
\sum_{s=1}^{t - 1} \left(\frac{1}{a_s} - \frac{1}{a_{s + 1}} + 2 - a_{s + 1}\right) M_s^2 + \frac{M_t^2}{a_t}
=
v^2 \sum_{s=1}^t a_s + 2 v \sum_{s=1}^t (1 - a_s) M_{s - 1} \zeta_s.
\]
Since $1/a_{s + 1} - 1/a_s \leq 1/2$ and $a_s \leq 1/2$, every coefficient on the left is at least one. Thus,
\[
0 \leq \frac{1}{t} \sum_{s=1}^t M_s^2
\leq
\frac{v^2}{t} \sum_{s=1}^t a_s + \frac{2 v}{t} \sum_{s=1}^t (1 - a_s) M_{s - 1} \zeta_s.
\]
The first term on the right tends to zero because $a_s \to 0$. To control the second, note that $(1 - a_s) M_{s - 1} \zeta_s$ has conditional mean zero and absolute value at most $v$. Hence, by the Azuma--Hoeffding inequality, for every $\varepsilon > 0$,
\[
\Prob\left(\left|\frac{1}{t} \sum_{s=1}^t (1 - a_s) M_{s - 1} \zeta_s\right| \geq \varepsilon\right)
\leq
2 \exp\left(-\frac{t \varepsilon^2}{2 v^2}\right).
\]
The right-hand side is summable in $t$. Applying the Borel--Cantelli lemma for $\varepsilon = 1/k$, $k \geq 1$, shows that the second average also converges to zero almost surely. Both terms in the bound on $t^{-1} \sum_{s=1}^t M_s^2$ therefore tend to zero almost surely, which proves the required condition.

%--------------------------------------------------------------------------------

\subsection{Proofs for Section~\ref{sec:experiments}}

\subsubsection{Proof of Lemma~\ref{lem:local-confidence-sequence}}

Since $W_{t + 1}$ is $\cF_t$-measurable and $K$ is a Borel set, $\tau_K$ is a stopping time, and $\chi_s \coloneqq \mathbf{1}\{s \le \tau_K\}$ is predictable. With $v_s \coloneqq M_{s - 1} - \nabla f(W_s)$, consider the stopped process

\[
    \mathcal L_t^{(K)}
    \coloneqq
    \exp\left\{
        \frac{1}{4\sigma_K^2}\sum_{s = 1}^t \chi_s
        \left(
            2\,\inner{v_s}{G_s - \nabla f(W_s)}
            - \frac12\,\norm{v_s}_F^2
        \right)
    \right\}.
\]
By predictability of $\chi_t$, we have that
\begin{align*}
    \E[\mathcal L_t^{(K)} \mid \cF_{t - 1}] &\le \mathbf{1} \{\chi_t = 1\} \E[\mathcal L_t^{(K)} \mid \cF_{t - 1}] + \E[ \mathbf{1} \{\chi_t = 0\} \mathcal L_t^{(K)} \mid \cF_{t - 1}] \\
    &\leq \mathbf{1} \{\chi_t = 1\} \mathcal L_{t - 1}^{(K)} + \mathbf{1} \{\chi_t = 0\} \mathcal L_{t - 1}^{(K)}  \\&= \mathcal L_{t - 1}^{(K)}.
\end{align*}
Here we used condition (ii) to bound the first term and the fact that $\mathcal L_t^{(K)} = \mathcal L_{t - 1}^{(K)}$ on $\{\chi_t = 0\}$ to simplify the second. Ville's inequality therefore implies that the event
\begin{equation*}
\mathcal E_\alpha^{(K)}
\coloneqq
\left\{ \forall t < \tau_K: \ 2 \sum_{s=1}^t \langle v_s, G_s - \nabla f(W_s) \rangle
\leq
\frac{1}{2} \sum_{s=1}^t \|v_s\|_F^2
+ 4 \sigma_K^2 \log(1/\alpha) \right\} 
\end{equation*}
has probability at least $1 - \alpha$. This is the local counterpart of~\eqref{eq:noise-event}. On this event, fix any $t < \tau_K$. Since the iterates $W_1, \ldots, W_{t + 1}$ lie in $K$, the convexity of $K$ and conditions (i) and (iii) ensure that all the deterministic steps in the proof of Theorem~\ref{thm:observable-confidence-sequence} remain valid with $L_K$ in place of $L$. Hence, with probability at least $1 - \alpha$, the bound holds simultaneously for all $t < \tau_K$. For $t \ge \tau_K$, it holds trivially.

%--------------------------------------------------------------------------------
%--------------------------------------------------------------------------------
%--------------------------------------------------------------------------------

\section{In-expectation convergence of Muon}
\label{sec:expectation-convergence}

Convergence bounds for the expected average gradient norm of Muon have been established in~\cite[Corollary~4.2]{shen2025convergence} and~\cite[Theorem~6 and Remark~7]{chang2025convergence}. We derive such bounds from our confidence sequences, recovering the $t^{-1/4}$ decay order up to logarithmic factors. The argument integrates the confidence bounds over the confidence level.

\begin{corollary}[In-expectation convergence of Muon]
\label{cor:expectation-convergence}
Suppose Assumptions~\ref{assump:smoothness}, \ref{assump:stochastic-gradients}, and~\ref{assump:subgaussian-noise} hold, let $\Delta > 0$ satisfy~\eqref{eq:initial-suboptimality}, and let $v > 0$ satisfy~\eqref{eq:total-conditional-variance}. If $W_1$ is deterministic and ideal Muon uses the parameters in~\eqref{eq:rate-time-offset}--\eqref{eq:rate-schedule}, then there exists a universal constant $K > 0$ such that, for every integer $t \geq t_0$,
\begin{equation}\label{eq:expectation-frobenius}
\E\left[\frac{1}{t} \sum_{s=1}^t \|\nabla f(W_s)\|_F\right]
\leq
K \left(\frac{r^2 L \Delta v^2}{t}\right)^{1/4} \left[1 + \log\left(1 + \frac{t}{t_0}\right)\right] + \sigma \sqrt{\frac{2\pi}{t}},
\end{equation}
\begin{equation}\label{eq:expectation-nuclear}
\E\left[\frac{1}{t} \sum_{s=1}^t \|\nabla f(W_s)\|_*\right]
\leq
K \left(\frac{r^2 L \Delta v^2}{t}\right)^{1/4} \left[1 + \log\left(1 + \frac{t}{t_0}\right)\right] + \sigma \sqrt{\frac{2\pi r}{t}}.
\end{equation}
\end{corollary}

Proposition~\ref{prop:confidence-sequence-rate} bounds $\E[U_t(\alpha)]$. Since $U_t(\alpha)$ need not cover the average gradient norm on every trajectory, this does not by itself bound the expected average gradient norm. Lemma~\ref{l:highprob-into-expected} closes this gap: it integrates the high-probability bound over all confidence levels at once. To apply it, we bound $U_t(\alpha)$ by the sum of a term independent of $\alpha$ and a term proportional to $\sqrt{\log(1/\alpha)}$.

\begin{lemma}
\label{l:highprob-into-expected}
Let $A, U$ be integrable random variables and $b > 0$. Assume that for every $\alpha \in (0, 1)$,
\[
\Prob\left(A \leq U + b \sqrt{\log(1/\alpha)}\right) \geq 1 - \alpha.
\]
Then
\[
\E[A] \leq \E[U] + \frac{b \sqrt{\pi}}{2}.
\]
\end{lemma}

\begin{proof}
Let $Z = A - U$. It is integrable and $\E[A] - \E[U] = \E[Z]$. The assumption reads
\begin{equation}\label{eq:hyp}
\Prob\left(Z > b \sqrt{\log(1/\alpha)}\right) \leq \alpha \qquad \forall \alpha \in (0, 1).
\end{equation}

\medskip
\noindent\emph{Tail bound.} For $t > 0$, take $\alpha = e^{-t^2/b^2} \in (0, 1)$, so that $b \sqrt{\log(1/\alpha)} = t$. Then~\eqref{eq:hyp} gives
\begin{equation}\label{eq:tail}
\Prob(Z > t) \leq e^{-t^2/b^2} \qquad \forall t > 0.
\end{equation}

\noindent\emph{Integration.} Since $Z_+ = \int_0^\infty \mathbf{1}\{Z > t\} \mathrm{d}t$, Tonelli's theorem yields $\E[Z_+] = \int_0^\infty \Prob(Z > t) \mathrm{d}t$. Using~\eqref{eq:tail} and the substitution $t = b s$,
\[
\E[Z] \leq \E[Z_+] = \int_0^\infty \Prob(Z > t) \mathrm{d}t \leq \int_0^\infty e^{-t^2/b^2} \mathrm{d}t = b \int_0^\infty e^{-s^2} \mathrm{d}s = \frac{b \sqrt{\pi}}{2}.
\]
\end{proof}

\begin{proof}[Proof of Corollary~\ref{cor:expectation-convergence}]
Fix an integer $t \geq t_0$ and write $A_t \coloneqq t^{-1} \sum_{s=1}^t \|\nabla f(W_s)\|_F$. We first prove~\eqref{eq:expectation-frobenius}. Throughout the proof, $c > 0$ denotes a universal constant whose value may change from line to line.

By~\eqref{eq:certificate-initialization}--\eqref{eq:observable-recursion}, $\alpha$ enters $C_t(\alpha)$ only through its initialization. Hence $C_t(\alpha) = \bar C_t + 8 \sigma^2 \log(1/\alpha)$, where $\bar C_t$ is the process~\eqref{eq:observable-recursion} started from $\bar C_0 \coloneqq (4/a_1 - 2) L \Delta$. Set
\[
V_t \coloneqq \frac{S_t}{t} + \sqrt{\frac{[\bar C_t]_+}{t}}, \qquad b_t \coloneqq \sigma \sqrt{\frac{8}{t}}.
\]
The prescribed stepsizes and momentum weights do not depend on $\alpha$, so neither does $V_t$. Using $\min\{C_t(\alpha), B_t(\alpha)\} \leq C_t(\alpha)$, then $[x + y]_+ \leq [x]_+ + y$ for $y \geq 0$, and $\sqrt{x + y} \leq \sqrt{x} + \sqrt{y}$ for $x, y \geq 0$, we get on every sample path and for every $\alpha \in (0, 1)$,
\begin{equation}\label{eq:expectation-split}
U_t(\alpha)
\leq
\frac{S_t}{t} + \sqrt{\frac{[\bar C_t]_+ + 8 \sigma^2 \log(1/\alpha)}{t}}
\leq
V_t + b_t \sqrt{\log(1/\alpha)}.
\end{equation}

The proof of Proposition~\ref{prop:confidence-sequence-rate} shows that the schedules~\eqref{eq:rate-time-offset}--\eqref{eq:rate-schedule} satisfy Assumption~\ref{assump:predictability}. Therefore Theorem~\ref{thm:observable-confidence-sequence} applies, and evaluating its time-uniform event at our fixed $t$ and using~\eqref{eq:expectation-split} gives
\[
\Prob\left(A_t \leq V_t + b_t \sqrt{\log(1/\alpha)}\right)
\geq
\Prob\left(A_t \leq U_t(\alpha)\right)
\geq
1 - \alpha \qquad \forall \alpha \in (0, 1).
\]
The random variables $A_t$ and $V_t$ are integrable. Indeed, $\|D_s\|_F \leq \sqrt r$ and the deterministic stepsizes bound the distance of every $W_s$, $s \leq t$, from the fixed initial point $W_1$. Smoothness therefore bounds the true gradients at these iterates. The total conditional variance bound~\eqref{eq:total-conditional-variance} then gives finite second moments for the stochastic gradients and momentum matrices, and hence integrability of $S_t$ and $\bar C_t$. Since $b_t > 0$ (as $\sigma > 0$), Lemma~\ref{l:highprob-into-expected} yields
\begin{equation}\label{eq:expectation-lemma-applied}
\E[A_t] \leq \E[V_t] + \frac{b_t \sqrt{\pi}}{2} = \E[V_t] + \sigma \sqrt{\frac{2\pi}{t}}.
\end{equation}

\medskip
\noindent\textbf{Bounding $\E[V_t]$.} We re-use the notation $P_t \geq 0$ defined in~\eqref{eq:rate-auxiliary-quantity}. The identity for $C_t(\alpha)$ stated in that proof becomes
\[
\bar C_t = P_t + 2 L \Delta - 2 L \sum_{s=1}^t \eta_s \|M_s\|_* + 2 L^2 \sum_{s=1}^t \eta_s^2 \rank(M_s).
\]
We bound the nonpositive term by zero. To control the sum involving the ranks, we use~\eqref{eq:rate-squared-updates} multiplied by $4 L$. This gives $2 L^2 \sum_{s=1}^t \eta_s^2 \rank(M_s) \leq L \Delta/4$, so $[\bar C_t]_+ \leq P_t + 3 L \Delta$ on every sample path. Jensen's inequality and~\eqref{eq:rate-auxiliary-bound} then give
\begin{equation}\label{eq:expectation-radius-bound}
\E\left[\sqrt{\frac{[\bar C_t]_+}{t}}\right]
\leq
\sqrt{\frac{\E[P_t]}{t}} + \sqrt{\frac{3 L \Delta}{t}}
\leq
c (L \Delta v^2)^{1/4} \frac{(t + t_0)^{1/4}}{\sqrt t} + \sqrt{\frac{3 L \Delta}{t}}.
\end{equation}
Combine this with the bound~\eqref{eq:rate-observable-average} on $\E[S_t/t]$. For $t \geq t_0$, we have $t + t_0 \leq 2t$ and $\sqrt{L \Delta}/(v \sqrt t) \leq 1/16$. The comparisons in the final part of the proof of Proposition~\ref{prop:confidence-sequence-rate} therefore give
\[
\E[V_t]
\leq
K \left(\frac{r^2 L \Delta v^2}{t}\right)^{1/4} \left[1 + \log\left(1 + \frac{t}{t_0}\right)\right]
\]
for a universal constant $K > 0$. Plugging this into~\eqref{eq:expectation-lemma-applied} proves~\eqref{eq:expectation-frobenius}.

\medskip
\noindent\textbf{Nuclear norm.} Write $A_t^* \coloneqq t^{-1} \sum_{s=1}^t \|\nabla f(W_s)\|_*$. The same splitting applied to~\eqref{eq:nuclear-observable-recursion} gives, on every sample path,
\[
U_t^*(\alpha) \leq V_t^* + \sqrt r b_t \sqrt{\log(1/\alpha)}, \qquad V_t^* \coloneqq \frac{S_t^*}{t} + \sqrt{\frac{r [\bar C_t]_+}{t}}.
\]
As above, $A_t^*$ and $V_t^*$ are integrable. By Corollary~\ref{cor:nuclear-confidence-sequence}, $\Prob(A_t^* \leq V_t^* + \sqrt r b_t \sqrt{\log(1/\alpha)}) \geq 1 - \alpha$ for every $\alpha \in (0, 1)$, and Lemma~\ref{l:highprob-into-expected} gives
\[
\E[A_t^*] \leq \E[V_t^*] + \sigma \sqrt{\frac{2\pi r}{t}}.
\]

We already controlled $\E[\sqrt{[\bar C_t]_+/t}]$ in~\eqref{eq:expectation-radius-bound}. Here we only have to multiply that bound by $\sqrt r$. For $t \geq t_0$, the resulting terms are bounded by a universal constant multiple of $(r^2 L \Delta v^2/t)^{1/4}$.

For the observable center, $\|D_s\|_* = \rank(M_s) \leq r$ and the triangle inequality give
\[
\E\left[\frac{S_t^*}{t}\right]
\leq
\frac{1}{t} \E\left[\sum_{s=1}^t \|M_s\|_*\right] + \frac{L r}{t} \sum_{s=1}^t \eta_s
\leq
\frac{1}{t} \E\left[\sum_{s=1}^t \|M_s\|_*\right] + \frac{4 \sqrt r (L \Delta)^{3/4}}{\sqrt v} \frac{(t + t_0)^{1/4}}{t}.
\]
The first term is controlled by~\eqref{eq:rate-average-momentum}. The second is bounded by a universal constant multiple of $(r^2 L \Delta v^2/t)^{1/4}$, again using $t + t_0 \leq 2t$ and $\sqrt{L \Delta}/(v \sqrt t) \leq 1/16$. Thus, after increasing $K$ if necessary,
\[
\E[V_t^*]
\leq
K \left(\frac{r^2 L \Delta v^2}{t}\right)^{1/4} \left[1 + \log\left(1 + \frac{t}{t_0}\right)\right].
\]
This proves~\eqref{eq:expectation-nuclear}.
\end{proof}

\end{document}